\documentclass[letterpaper,journal]{IEEEtran}

\usepackage{amsmath,amsfonts}
\usepackage{algorithm}
\usepackage{algpseudocode}
\usepackage{graphicx}
\usepackage{tikz}
\usetikzlibrary{arrows.meta,calc,patterns,shapes.geometric}
\usepackage{overpic}
\usepackage[caption=false,font=footnotesize]{subfig}
\usepackage{array}
\usepackage{tabularx}
\usepackage{booktabs}
\usepackage{multirow}
\usepackage{xcolor}
\usepackage{pifont}
\usepackage{textcomp}
\usepackage{stfloats}
\usepackage{url}
\usepackage{verbatim}
\usepackage{cite}
\usepackage[colorlinks=true,linkcolor=blue,citecolor=blue]{hyperref}

\usepackage[table]{xcolor}

\usepackage[table]{xcolor}
\definecolor{bestcolor}{RGB}{255,218,163}
\newcommand{\bestcell}[1]{\cellcolor{bestcolor}#1}

\begin{document}

\title{Event-CFAR: Background-Adaptive Event Denoising via Constant False Alarm Rate Detection}

\author{Yunze Xiao, Liang Geng, Wenjia Ju, Nan Di$^{*}$, Hong Ren, and Jinchen Jiang%
	\thanks{Supported by Science Challenge Project, No.TZ2026002. This work was also supported by the Department of Science, Technology and Informatization, Ministry of Education of the People's Republic of China, under Project No. 8091B042240.}%
	\thanks{Yunze Xiao, Liang Geng, Wenjia Ju, and Nan Di are with the Academy for Advanced Interdisciplinary Studies, Northeast Normal University, Changchun 130024, China (e-mail: xiaoyunze@nenu.edu.cn; din967@nenu.edu.cn).}%
	
	\thanks{Hong Ren and Jinchen Jiang are with the Changchun Institute of Optics, Fine Mechanics and Physics, Chinese Academy of Sciences, Changchun 130033, China.}%
	\thanks{$^{*}$Corresponding author: Nan Di.}%

}

\maketitle

\begin{abstract}

Event cameras offer high temporal resolution and dynamic range, but background activity (BA) noise can reduce the reliability of downstream vision tasks. BA-noise statistics may vary over time, across scenes, and between polarities, causing fixed thresholds to retain excessive noise or reject valid events. To address this problem, we propose Event-CFAR, a background-adaptive denoising method based on the constant false alarm rate principle. First, we construct P-count, a polarity-aware bidirectional statistic that measures local support by counting same-polarity events within short past and future spatiotemporal neighborhoods. Event-CFAR estimates the distribution of P-count under the background-noise hypothesis from the current background state and generates integer thresholds conditioned on temporal blocks and event polarities. By estimating positive and negative BA states separately within each temporal block, it tracks temporal variations and accounts for polarity-dependent noise characteristics. This mechanism reduces threshold mismatch and adapts to different noise levels and polarity distributions. We also construct BA-Shift, a controlled evaluation dataset containing temporal variations in noise intensity and shifts in the noise-polarity distribution. Experiments show that, using a single parameter configuration, Event-CFAR maintains a stable balance between noise suppression and event preservation across uniform and temporally varying BA noise, while remaining robust to controlled polarity-distribution shifts.

\end{abstract}
	
	\begin{IEEEkeywords}
		Event camera, event stream denoising, background activity noise,
		constant false alarm rate, adaptive threshold, polarity.
	\end{IEEEkeywords}
	
	\section{Introduction}

	\IEEEPARstart{E}{vent cameras} are asynchronous visual sensors in which each pixel independently responds to changes in scene brightness and outputs visual information as an event stream. Compared with conventional frame-based cameras, event cameras offer several advantages, including microsecond-level temporal resolution and high dynamic range. 
	
	Each event is typically represented as a four-tuple $e=(x,y,t,p)$, where $(x,y)$ denotes its pixel location, $t$ denotes its timestamp, and $p\in\{-1,+1\}$ denotes its polarity. A positive- or negative-polarity event is generated when the change in logarithmic intensity at a pixel reaches the corresponding contrast threshold. In practical imaging scenarios, however, event streams are affected by sensor noise and nonidealities.
	Background activity (BA) noise is one of the most common sources of interference in event streams. Removing BA events reduces unreliable input and alleviates the processing burden on downstream tasks, making BA denoising an important problem in event-based vision.

	Existing event-stream denoising methods follow several technical directions, among which approaches based on local spatiotemporal correlations are widely used. These methods construct event-support representations from spatial, temporal, and polarity relationships. Their underlying assumption is that signal events triggered by moving edges usually receive coherent support from neighboring events, whereas randomly generated BA events tend to exhibit weaker local correlations. Representative methods include the Background Activity Filter (BAF)~\cite{BAF}, Double Window Filter (DWF)~\cite{STCF}, and Spatio-Temporal Correlation Filter (STCF)~\cite{STCF}. More recent methods construct richer local statistics: the Event-Based Bilateral Filter (EBF)~\cite{EBF} uses the temporal freshness of neighboring events with the same polarity, while Polarity-Focused Denoising (PFD)~\cite{PFD} characterizes polarity variation associated with motion.

	The above methods demonstrate that local spatial, temporal, and polarity relationships can provide effective cues for distinguishing signal events from BA noise. However, constructing a discriminative event-support statistic alone does not fully address the event denoising problem; an appropriate decision boundary for the statistic must also be determined according to the noise background. This is particularly important in practical event streams because the statistical characteristics of BA noise are not necessarily stationary. Its generation probability may be affected by illumination conditions, sensor settings, and pixel-level nonidealities, resulting in temporal and spatial variations~\cite{gallego2020event,wang2020event}. Moreover, variations in contrast thresholds and inconsistencies in pixel responses may cause positive- and negative-polarity events to exhibit different noise response characteristics~\cite{wang2020event}. Consequently, when the BA-noise state changes, a fixed decision threshold may become mismatched with the current background, causing the same support value to correspond to different risks of noise retention or signal rejection. To address this issue, we introduce the concept of constant false alarm rate (CFAR) detection. CFAR is a classical background-adaptive detection strategy that dynamically determines the decision threshold according to the statistical state of the current background. In event denoising, incorrectly retaining a BA-noise event as a signal event can be interpreted as a false alarm, thereby establishing a statistical connection between BA-background estimation and event decision-threshold selection.
    
	Based on the above motivation, we propose Event-CFAR (E-CFAR), whose core innovation lies in introducing the constant false alarm rate detection principle into event denoising and unifying local event-support modeling with background-adaptive decision making. First, we construct a bidirectional polarity-aware event-counting statistic, termed P-count, which characterizes local correlation by counting the same-polarity support received by the current event within short past and future spatiotemporal neighborhoods. The future window supplements the potentially insufficient historical support available to events at the beginning of a local signal structure. On this basis, E-CFAR estimates the current BA background over temporal blocks to adaptively track changes in noise intensity within a sequence. Meanwhile, it models the noise states of positive- and negative-polarity events separately to accommodate differences between the two polarities. E-CFAR then adaptively generates a corresponding integer decision threshold for P-count according to the estimated background statistics and a prescribed target false-alarm probability. Consequently, the operating point of P-count can be dynamically adjusted along both the temporal and polarity dimensions, thereby reducing threshold mismatch caused by changes in the BA-noise state and improving robustness across different noise levels and noise-polarity distributions. Since P-count uses both past and future events and background estimation is performed over complete temporal blocks, E-CFAR is formulated in this work as an offline event-stream denoising method.
	
	The main contributions of this work are summarized as follows:

	\begin{itemize}
		\item
		We introduce P-count, a polarity-aware bidirectional spatiotemporal event-support statistic. Unlike local statistics that rely solely on historical events, P-count jointly exploits same-polarity events within short past and future neighborhoods, allowing subsequent events to supplement insufficient historical support at the beginning of local signal structures and thereby enhancing the separability between signal events and BA noise.
		
		\item
		We introduce the CFAR detection principle into event denoising and propose E-CFAR, a background-adaptive decision method. E-CFAR estimates the BA background from low-activity regions within each temporal block, models the noise states of positive- and negative-polarity events separately, and generates integer decision thresholds for P-count based on a Poisson background model and a target false-alarm probability. Consequently, using a fixed set of model parameters, E-CFAR adaptively adjusts the operating point along both the temporal and polarity dimensions, reducing threshold mismatch across different noise levels and noise-polarity distributions.
		
		\item
		We construct BA-Shift, a controlled evaluation dataset, and systematically validate the proposed method in conjunction with multiple public datasets. Experimental results demonstrate that, using a single parameter configuration, E-CFAR maintains a more stable balance between noise suppression and valid-event preservation and exhibits favorable robustness to temporal variations in noise intensity and shifts in the noise-polarity distribution.
	\end{itemize}

	\section{Related Work}
	
	\subsection{Non-Learning-Based Event Denoising}
    	
    A major category of event-stream denoising methods exploits the local spatiotemporal correlation of genuine events for noise suppression. The underlying assumption is that events triggered by real brightness changes, especially those generated along motion edges, usually receive support from nearby events within a limited spatiotemporal neighborhood, whereas BA events tend to appear in an isolated manner. Therefore, early approaches mainly focused on determining whether sufficient recent activity existed around each event.
    
    BAF~\cite{BAF} utilizes recent triggering information from neighboring pixels and rejects events lacking sufficient spatiotemporal support within a predefined correlation interval. Khodamoradi and Kastner proposed an $O(N)$-space spatiotemporal filter~\cite{Khodamoradi2018ONSF} that preserves correlation-based event selection while reducing the memory required to maintain neighborhood states. Guo and Delbruck subsequently introduced the Fixed Window Filter, DWF, and STCF~\cite{STCF}. DWF maintains event states using two compact windows and updates them according to the classification results of newly arriving events, whereas STCF extends local correlation filtering based on BAF.
    Another group of approaches characterizes local support through event density. Feng et al.~\cite{Feng2020EventDensity} proposed an event-density-based denoising method that evaluates event density within local spatiotemporal regions and preserves events with sufficient neighborhood activity. DBSD~\cite{DBSD} performs event-stream filtering based on event density by employing a clustering method.
	IETS~\cite{IETS} was originally proposed for event-based object classification. It focuses on inceptive events and constructs cleaner time surfaces with sharper temporal localization.

    Recently, rule-based methods have further incorporated temporal weighting and polarity information. EBF~\cite{EBF} assigns weights to neighboring events according to their temporal differences and polarity relationships, accumulates them into a continuous correlation score, and performs event selection through a decision threshold. PFD \cite{PFD} further exploits local polarity consistency and temporal polarity variations to suppress noise. The recently proposed Spatio-Temporal Polarity Interaction Filter (SPIF)~\cite{SPIF} combines temporal proximity, spatial distance, and polarity relationships to construct weighted neighborhood support, while using recent activation history of the central pixel to reduce unreliable support caused by persistent activity. These methods demonstrate the importance of polarity-aware local statistics for event denoising.
    Beyond neighborhood-rule-based approaches, the Probabilistic Undirected Graph Model (PUGM)~ \cite{PUGM} establishes dependencies among neighboring events and optimizes a corresponding energy function for denoising.
    
	Overall, non-learning event-denoising methods exploit diverse event structures through mechanisms ranging from local correlation, event density, temporal weighting, and polarity interaction to probabilistic graphical modeling. Among these directions, local correlation-based approaches motivate our use of an explicit event-support statistic. Complementarily, we investigate how an estimate of the current BA background can condition the decision applied to that statistic.
	
	\subsection{Learning-Based Event Denoising}

	Learning-based approaches have been introduced to capture complex spatiotemporal structures that are difficult to characterize using handcrafted rules. Baldwin \textit{et al.}~\cite{Baldwin2020EDnCNN} proposed the Event Probability Mask to obtain event-level supervision and trained an Event Denoising Convolutional Neural Network to classify signal and noise events. EventZoom~\cite{Duan2021EventZoom} adopts a different formulation and jointly performs event denoising and super-resolution reconstruction using a 3D U-Net trained in a noise-to-noise manner. Unlike approaches that convert asynchronous event streams entirely into conventional frame representations, AEDNet~\cite{Fang2022AEDNet} directly models correlations among irregular event data and learns spatiotemporal features for event-wise denoising.

    For efficient event-level classification, Guo and Delbruck introduced the Multilayer Perceptron Denoising Filter (MLPF)~\cite{STCF}, which uses local timestamp-surface neighborhoods as input to a lightweight single-hidden-layer multilayer perceptron. 
    More recently, stronger sequence modeling and attention mechanisms have been explored. EDformer~\cite{Jiang2024EDformer} employs a Transformer-based architecture to model dependencies among events under varying noise conditions. EDmamba~\cite{Ruan2025EDmamba} represents events as polarity-aware spatiotemporal event clouds and utilizes state-space models to capture spatial structures and temporal dynamics with relatively low computational complexity.
    
    Learning-based and model-based denoising offer complementary ways to represent event structure. Learning-based methods can capture complex higher-order spatiotemporal dependencies from data. In contrast, this work studies a training-free formulation with an explicit event-support statistic, an interpretable BA background model, and a background-conditioned decision rule.
	
    \subsection{Constant False Alarm Rate Detection}
    
    CFAR detection is a classical statistical detection approach. Its central idea is to estimate the current environment from background observations and derive a detection threshold for a prescribed false-alarm probability~\cite{Hansen1973CFAR}. Representative formulations include cell-averaging CFAR, which estimates the background level by averaging reference observations, and ordered-statistic CFAR, which uses an ordered reference sample to improve robustness in nonhomogeneous or multiple-target environments~\cite{Hansen1973CFAR,Rohling1983OSCFAR}.
    
	The CFAR principle is relevant to event-stream denoising because both problems require decision-making under background conditions whose statistical characteristics may vary. However, event data consist of sparse and asynchronous observations in the $(x,y,t,p)$ space, and signal events and BA noise may coexist within the same spatiotemporal neighborhood. Therefore, the detection cells and reference windows used in conventional radar CFAR cannot be directly transferred to the event domain. The event-domain background model and decision construction are introduced in the following section.

    \section{Proposed Methods}
    
    \subsection{P-count: Polarity-Aware Bidirectional Event Counting}
    
    \subsubsection{Motivation and Formulation}
        \begin{figure}[t]
    	\centering
    	\includegraphics[width=\linewidth]{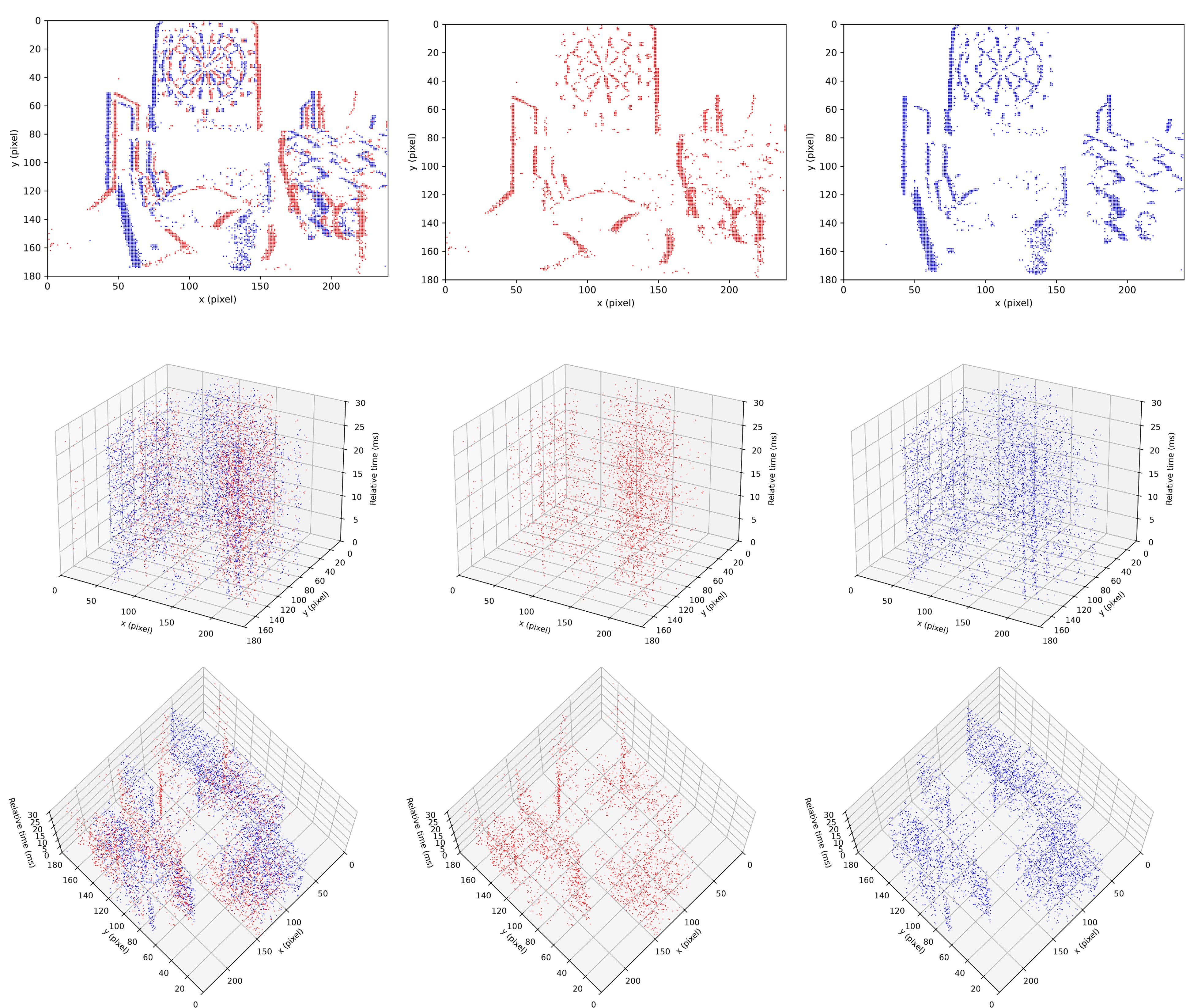}
    	\caption{\textbf{Visual motivation for local P-count support.} Spatial projection and two three-dimensional views of the \textit{Slider\_depth} event stream are shown for all events and for the two polarities separately. The local short line-like structures in the $x$-$y$-$t$ space motivate the use of compact spatial and temporal neighborhoods with polarity-specific support.}
    	\label{fig:pcount-motivation}
    \end{figure}
    
	To improve the separability between signal and noise events, we design a local support statistic for offline event-stream denoising. Over a short temporal interval, the displacement of a moving local structure is limited. If its image-plane velocity is $\mathbf{v}=(v_x,v_y)$, its displacement over $\Delta t$ can be approximated by
	\begin{equation}
		\Delta \mathbf{x} \approx \mathbf{v}\Delta t,
		\qquad
		\|\Delta \mathbf{x}\| \approx \|\mathbf{v}\|\,|\Delta t|.
		\label{eq:local_motion}
	\end{equation}
	
	Thus, for sufficiently small $|\Delta t|$, events generated by the same moving structure tend to remain within a compact spatial neighborhood. Events triggered by the same local intensity transition also tend to preserve their polarity over such a short interval. Consequently, signal events are more likely to exhibit repeated same-polarity support within a compact spatiotemporal neighborhood, whereas randomly generated BA noise generally lacks such local coherence. This provides a simple physical motivation for using short-term same-polarity event support as the basis of P-count.
	
	This observation is illustrated in Fig.~\ref{fig:pcount-motivation} using the \textit{Slider\_depth} sequence from ECD17~\cite{Mueggler2017ECD}. In the three-dimensional views, events associated with moving edges form locally coherent structures in the $x$-$y$-$t$ space, which become more apparent when the two polarities are displayed separately. This further motivates measuring same-polarity support within a compact spatial neighborhood and a short temporal interval.

    However, relying solely on historical events has an inherent limitation. When a moving edge has just entered the local neighborhood, or when a sequence of signal events has only begun to emerge, the current event may not yet have accumulated sufficient historical support. If the decision is made only from past events, such signal events are more likely to be incorrectly rejected as noise. Based on this observation, we exploit local event information from both before and after the current event and construct a bidirectional same-polarity event counting statistic, termed P-count. By jointly utilizing same-polarity neighboring events within short past and future temporal windows, P-count allows subsequent events to supplement the limited historical support available to early signal events.
    
\begin{figure}
		\centering
		\begin{overpic}[percent,width=\linewidth]{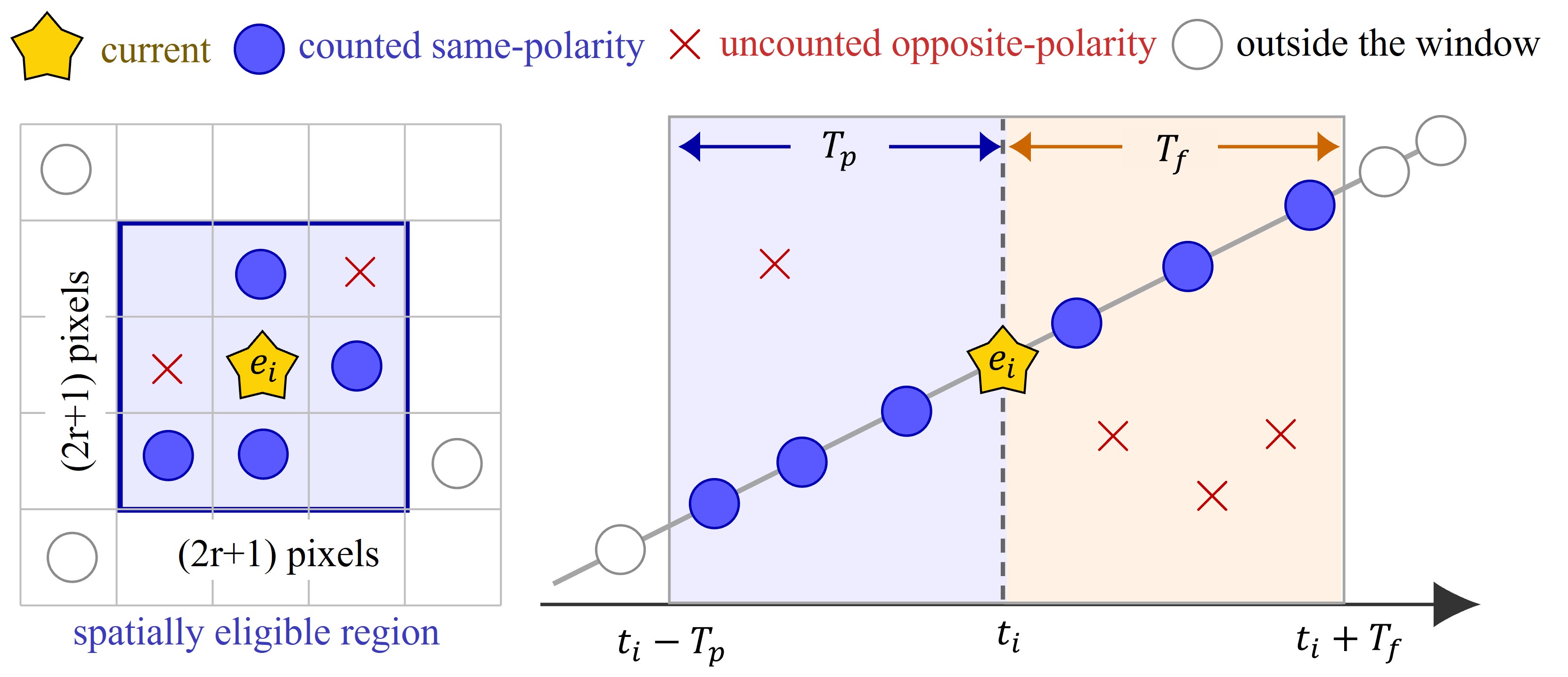}
			\put(17,-2){\makebox(0,0){\scriptsize\textbf{(a) Spatial neighborhood}}}
			\put(67,-2){\makebox(0,0){\scriptsize\textbf{(b) Bidirectional temporal support}}}
		\end{overpic}
		\caption{Mechanism of P-count. (a) Spatial support is restricted to a $(2r+1)\times(2r+1)$ neighborhood centered at the current event. (b) Same-polarity events within the past and future temporal windows are counted, whereas opposite-polarity events, events outside the support region, and the current event itself are excluded.}
		\label{fig:p-count}
	\end{figure}

    Fig.~\ref{fig:p-count} illustrates the spatial and temporal support construction in P-count. Only same-polarity events that fall within both the spatial neighborhood and the bidirectional temporal window contribute to the count. Opposite-polarity events, events outside either boundary, and the current event itself are excluded.

	Since the above local support is mainly reflected by the repeated occurrence of same-polarity neighboring events within a short temporal interval, we use the event count as a direct measure of such support without introducing additional handcrafted weighting functions. Specifically, for a current event $e_i$, we examine a past temporal window of length $T_p$ and a future temporal window of length $T_f$ within its spatial neighborhood, while retaining only neighboring events with the same polarity as the current event. Accordingly, the bidirectional same-polarity neighborhood is defined as
    \begin{equation}
    	\Omega_i(T_p,T_f,r)
    	=
    	\left\{
    	e_j:
    	\begin{array}{l}
    		|x_j-x_i|\le r,\ |y_j-y_i|\le r,\\
    		t_i-T_p \le t_j \le t_i+T_f,\\
    		p_j=p_i,\ j\neq i
    	\end{array}
    	\right\},
    \end{equation}
    here, $T_p$ and $T_f$ denote the lengths of the past and future temporal windows, respectively, and $r$ denotes the spatial neighborhood radius. The corresponding spatial window size is therefore $(2r+1)\times(2r+1)$. The current event $e_i$ itself is excluded from the count.
    
    Based on this neighborhood definition, the P-count score is given by the number of events contained in the bidirectional same-polarity neighborhood:
    \begin{equation}
    	C_i
    	=
    	\left|
    	\Omega_i(T_p,T_f,r)
    	\right|.
    	\label{eq:pcount}
    \end{equation}
    
    A larger $C_i$ indicates that the current event receives stronger same-polarity support within its local spatiotemporal neighborhood, whereas a smaller $C_i$ indicates weaker structured support around the event.
    
    \subsubsection{Computation Procedure}
    
    The computation of P-count is summarized in Algorithm~\ref{alg:pcount}. Given the predefined spatial and temporal neighborhoods, P-count directly accumulates same-polarity neighboring events for each event according to Eq.~\eqref{eq:pcount}.
    
    \begin{algorithm}[t]
    	\caption{Polarity-Aware Bidirectional Event Counting}
    	\label{alg:pcount}
    	\begin{algorithmic}[1]
    		\Require Time-ordered event stream $\mathcal{E}=\{e_i\}_{i=1}^{N}$
    		\Statex \textbf{Parameters:} $T_p=15\,\mathrm{ms}$, $T_f=15\,\mathrm{ms}$, and $r=1$ ($3\times3$ spatial window)
    		\Ensure P-count scores $\{C_i\}_{i=1}^{N}$
    		
    		\For{$i=1$ to $N$}
    			\State $C_i \gets 0$
    			\State Retrieve $\mathcal{W}_i=\{e_j:t_i-T_p\le t_j\le t_i+T_f\}$ using timestamp bounds
    			\ForAll{$e_j\in\mathcal{W}_i$}
    				\If{$j \neq i$
    					\textbf{and} $|x_j-x_i|\le r$
    					\textbf{and} $|y_j-y_i|\le r$
    					\textbf{and} $p_j=p_i$}
    					\State $C_i \gets C_i + 1$
    				\EndIf
    			\EndFor
    		\EndFor
    		
    		\State \Return $\{C_i\}_{i=1}^{N}$
    	\end{algorithmic}
    \end{algorithm}
    
	The P-count parameters used in this work are selected on the \textit{Slider\_depth} sequence of ECD17~\cite{Mueggler2017ECD}, with Poisson noise added at levels of 15\%, 30\%, and 50\%, following the noise modeling commonly adopted in existing event denoising methods~\cite{BA1,PUGM,PFD}.
	Because this stage evaluates the event ranking induced by the support statistic independently of any specific decision threshold, the mean area under the receiver operating characteristic curve (AUC), averaged over the three noise levels, is used as the selection criterion.

    \subsection{E-CFAR: Background-Adaptive Event Denoising}
    \label{sec:ecfar}

	P-count measures the local support received by an event, but the support score alone does not determine the decision boundary between signal and noise. Since BA noise intensity may vary over time and across event polarities, the decision process should also account for the background state associated with the current event.
	
\begin{figure}[t]
		\centering
		\begin{overpic}[width=\linewidth]{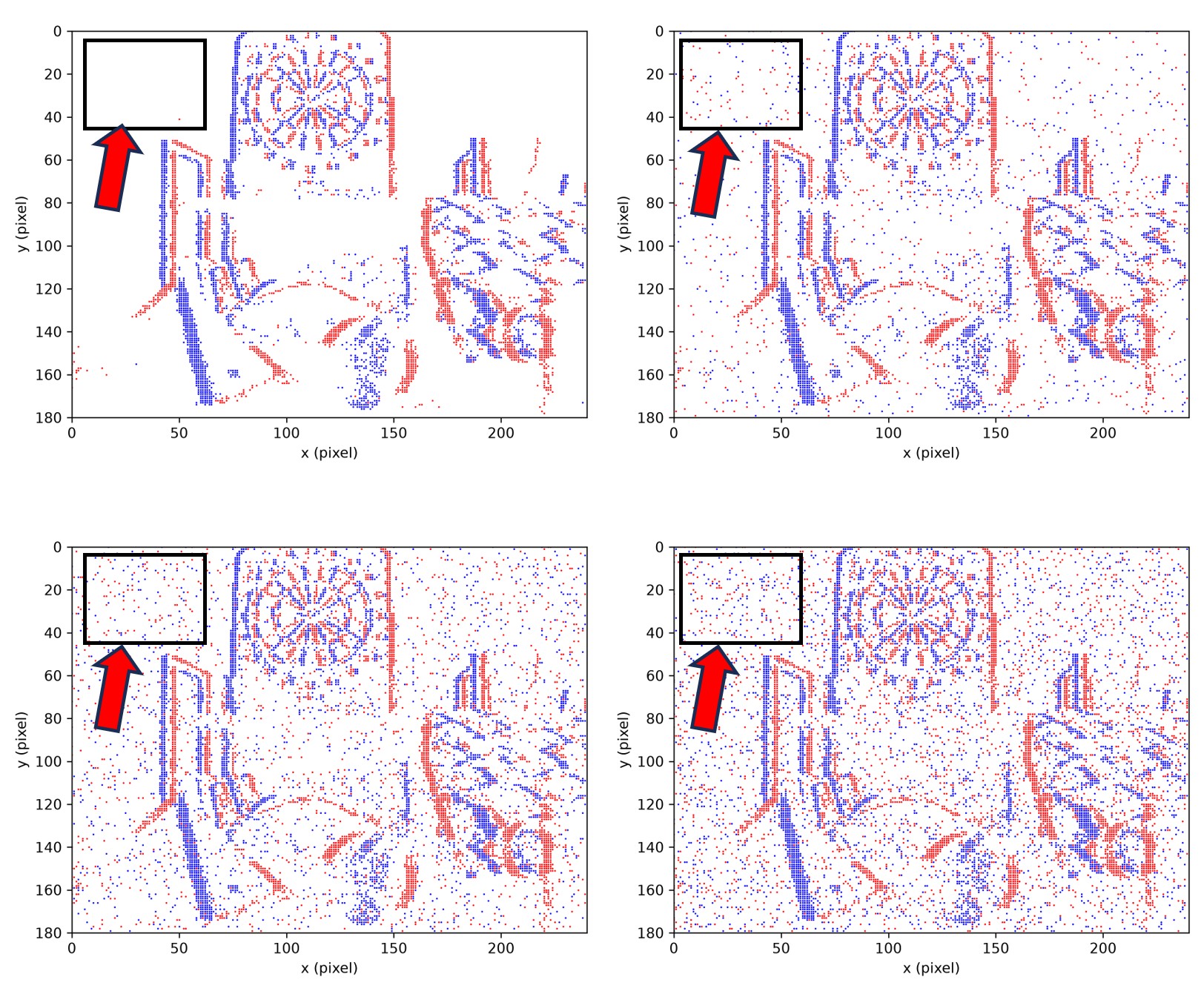}
			\put(24,41){\textbf{(a)}}
			\put(74,41){\textbf{(b)}}
			\put(24,-2){\textbf{(c)}}
			\put(74,-2){\textbf{(d)}}
		\end{overpic}
		\caption{Illustration of low-activity regions under different BA noise levels on the \textit{Slider\_depth} sequence from ECD17.
			(a) Noise-free event stream.
			(b)--(d) Event streams corrupted with 15\%, 30\%, and 50\% Poisson BA noise, respectively.
			The black boxes indicated by the arrows denote the same low-activity region.
			Although progressively more noise events appear in this region as the noise level increases, its event count remains lower than that of signal-active regions with the same spatial area and temporal interval.
			This property motivates the use of low-activity regions as background references for estimating BA noise statistics.}
		\label{fig:ecd17-sliderdepth-e-cfar}
	\end{figure}

	The basic idea of E-CFAR is to estimate the statistical state of BA noise from locally low-activity regions. As illustrated in Fig.~\ref{fig:ecd17-sliderdepth-e-cfar}(a)--(d), the selected region contains few or almost no events in the noise-free case, while progressively more events appear as the BA noise level increases. Nevertheless, over the same spatial area and temporal interval, its event count remains lower than that of signal-active regions, where signal events are mainly concentrated around moving edges and intensity changes. E-CFAR therefore uses such low-activity regions as background references to estimate the positive- and negative-polarity BA rates separately.
	
\begin{figure*}[t]
		\centering
		\includegraphics[width=1\linewidth]{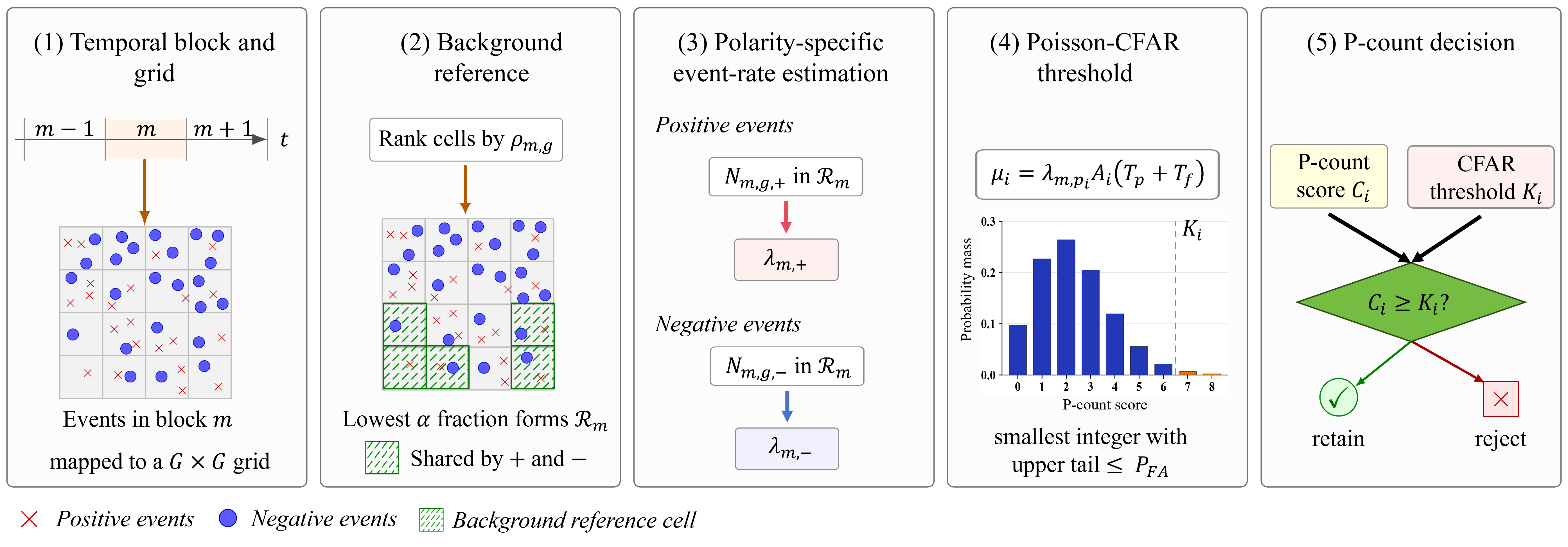}
		\caption{\textbf{Mechanism of E-CFAR background-adaptive event denoising.} The current temporal block is mapped to a spatial grid, and its low-activity cells form a background reference set shared by both polarities. Positive- and negative-polarity BA rates are estimated separately from the current block. For each event, the polarity-conditioned background expectation determines an integer Poisson-CFAR threshold, which is compared with the P-count score to produce the final decision. 
}
		\label{fig:cfar}
	\end{figure*}

	Based on these background estimates, E-CFAR formulates event classification as a statistical hypothesis test. Under the null hypothesis $\mathcal{H}_0$, the observed P-count is modeled as a Poisson random variable generated by BA noise. The estimated noise rate, together with a prescribed false-alarm probability $P_{\mathrm{FA}}$, determines an adaptive significance threshold. If the observed P-count falls in the low-probability upper tail of the noise distribution, its local support is considered significantly higher than that expected from the BA background and the event is retained. Otherwise, it is rejected as noise. The flowchart is shown in Fig.~\ref{fig:cfar}.

    \subsubsection{Temporally and Polarity-Adaptive Background Estimation}
    
    For each event, E-CFAR considers the hypotheses $\mathcal{H}_0$: $e_i$ is BA noise, and $\mathcal{H}_1$: $e_i$ is a signal event. Under $\mathcal{H}_0$, retaining an event corresponds to a false alarm.
    
    To capture temporal variations of BA noise, the event stream is divided into temporal blocks of duration $\Delta T_B$. The image plane is further partitioned into a $G \times G$ grid. For the $m$-th temporal block, let $N_{m,g,p}$ denote the number of events with polarity $p$ in grid cell $g$, and let $A_g$ denote the area of that cell. We first calculate the joint event density of each cell as
    \begin{equation}
    	\rho_{m,g}
    	=
    	\frac{N_{m,g,+}+N_{m,g,-}}
    	{A_g\Delta T_B}.
    	\label{eq:joint_density}
    \end{equation}
    The grid cells are ranked according to $\rho_{m,g}$, and the lowest-activity fraction $\alpha$ is selected as the background reference set $\mathcal{R}_m$. This strategy reduces contamination from highly active regions that are more likely to contain signal events.
    
    The same reference set is shared by the two polarities so that their background statistics are estimated over a consistent spatial region. However, their BA rates are calculated independently:
    \begin{equation}
    	\lambda_{m,p}
    	=
    	\frac{\sum_{g\in\mathcal{R}_m}N_{m,g,p}}
    	{\Delta T_B\sum_{g\in\mathcal{R}_m}A_g},
    	\qquad p\in\{+,-\}.
    	\label{eq:lambda_raw}
    \end{equation}
    Thus, E-CFAR allows $\lambda_{m,+}\neq\lambda_{m,-}$ within the same temporal interval. Because the rate is estimated independently from the events in each current block, it also allows $\lambda_{m,p}\neq\lambda_{m-1,p}$ and can represent temporal changes in BA intensity without carrying a background estimate across block boundaries. The two polarity-specific rates can therefore evolve independently over time, enabling E-CFAR to jointly accommodate temporal variation and polarity asymmetry in the BA background.
    
    \subsubsection{Poisson-CFAR Adaptive Threshold}
    
    For an event $e_i$ belonging to temporal block $m$ with polarity $p_i$, the expected number of BA events within its P-count support region is estimated as
    \begin{equation}
    	\mu_i
    	=
    	\lambda_{m,p_i}
    	A_i(T_p+T_f),
    	\label{eq:poisson_mu}
    \end{equation}
    where $A_i$ denotes the valid spatial area of the P-count neighborhood after boundary clipping. Since $\lambda_{m,p_i}$ is estimated from the current temporal block and conditioned on event polarity, the expected BA support is adapted to both the current background intensity and the polarity of the event.
    
    Under the BA-noise hypothesis, the P-count statistic is modeled as
    \begin{equation}
    	C_i \mid \mathcal{H}_0
    	\sim
    	\operatorname{Poisson}(\mu_i).
    	\label{eq:poisson_model}
    \end{equation}
    
    Given a prescribed false-alarm probability $P_{\mathrm{FA}}$, E-CFAR determines the minimum integer threshold whose upper-tail probability under the BA-noise hypothesis does not exceed $P_{\mathrm{FA}}$:
    \begin{equation}
    	K_i
    	=
    	\min\left\{
    	k\ge1:
    	\Pr(C_i\ge k\mid\mathcal{H}_0)
    	\le P_{\mathrm{FA}}
    	\right\}.
    	\label{eq:cfar_threshold}
    \end{equation}
    The final decision is $\hat{y}_i=\mathbb{I}(C_i\ge K_i)$, where $\hat{y}_i=1$ indicates that the event is retained.
	    
	The resulting threshold is both temporally adaptive and polarity conditioned. When the BA level increases from one temporal block to another, the corresponding current-block rate $\lambda_{m,p}$ increases, resulting in a larger $\mu_i$ and consequently a more restrictive threshold. Conversely, a lower BA level produces a smaller threshold. Positive- and negative-polarity events are evaluated using their respective background statistics. For the same spatial support area, $\lambda_{m,+}>\lambda_{m,-}$ leads to a positive-polarity threshold no smaller than the negative-polarity threshold under the same $P_{\mathrm{FA}}$.

	E-CFAR thus adapts the operating point of P-count along both the temporal and polarity dimensions. This is particularly important when the BA intensity changes within a sequence or when one polarity contains substantially more BA noise than the other.
    
    \subsubsection{Computation Procedure}
    
	\begin{algorithm}[t]
		\caption{E-CFAR Event-Stream Denoising}
		\label{alg:ecfar}
		\begin{algorithmic}[1]
			\Require Event stream $\mathcal{E}$; P-count scores $\{C_i\}$
			\Statex \textbf{E-CFAR parameters:}
			$\Delta T_B=45\,\mathrm{ms}$, $G=40$, 
			$\alpha=0.30$, and $P_{\mathrm{FA}}=0.01$
			\Ensure Event predictions $\{\hat{y}_i\}_{i=1}^{N}$
			
			\State Partition $\mathcal{E}$ into consecutive temporal blocks
			$\{\mathcal{E}_m\}$ of duration $\Delta T_B$
			
			\ForAll{temporal blocks $\mathcal{E}_m$}
			\State Partition the image plane into a $G\times G$ grid
			\State Compute joint activity density $\rho_{m,g}$
			\State Select the lowest $\alpha$ fraction of grid cells as $\mathcal{R}_m$
			\State Estimate polarity-specific BA rates
			$\lambda_{m,+}$ and $\lambda_{m,-}$
			\ForAll{$e_i\in\mathcal{E}_m$}
			\State $\mu_i \gets
			\lambda_{m,p_i}A_i(T_p+T_f)$
			\State Determine $K_i$ from the Poisson-CFAR criterion
			\State $\hat{y}_i \gets \mathbb{I}(C_i\ge K_i)$
			\EndFor
			\EndFor
			
			\State \Return $\{\hat{y}_i\}_{i=1}^{N}$
		\end{algorithmic}
	\end{algorithm}
    
	The overall E-CFAR procedure is summarized in Algorithm~\ref{alg:ecfar}. The method first uses P-count to characterize the local support of each event, then estimates the BA noise background over consecutive temporal blocks, and determines an adaptive decision threshold for each event according to its temporal block and polarity.
	
	For parameter setting, E-CFAR directly adopts the P-count parameters determined in the preceding subsection without further adjustment. The background-estimation parameters and the target false-alarm probability are selected using the same \textit{Slider\_depth} sequence and noise settings as P-count, with the mean balanced accuracy over the three noise levels serving as the selection criterion. The selected $P_{\mathrm{FA}}=0.01$ is fixed in all subsequent experiments.

	\subsection{Complexity and Latency}
	
	For P-count, the local accumulation cost per event is constant when the spatial window size is fixed, yielding a time complexity of $\mathcal{O}(N)$ for $N$ events. For E-CFAR, event accumulation also has linear complexity. With a fixed grid resolution, selecting reference cells and estimating the background incur constant overhead per temporal block. Therefore, provided that the number of temporal blocks grows at most linearly with the number of events, both P-count and E-CFAR have an overall time complexity of $\mathcal{O}(N)$.
	
	Regarding latency, P-count uses a future temporal window and must wait for subsequent events before making a decision for the current event. We set $T_f=15$ ms, requiring events within the following 15 ms. In addition, E-CFAR estimates the background from complete temporal blocks, so decisions must also wait until the corresponding block is available. Thus, the proposed method targets offline event stream denoising rather than strictly causal online processing. This design aims to improve the separation between signal and noise while maintaining stable background estimation.

	\section{Experimental}
	\subsection{Experimental Setup}
    
    \subsubsection{Evaluation Metrics}
    
	We evaluate denoising results using the noise event rejection rate (NERR), valid event rejection rate (VERR), balanced accuracy (BACC), and F1 score. Let TP, TN, FP, and FN denote the numbers of correctly retained signal events, correctly rejected noise events, incorrectly retained noise events, and incorrectly rejected signal events, respectively.

    NERR and VERR directly characterize the two fundamental objectives of event denoising: noise suppression and signal-event preservation. They are defined as
    \begin{equation}
    	\mathrm{NERR}
    	=
    	\frac{\mathrm{TN}}
    	{\mathrm{TN}+\mathrm{FP}},
    	\label{eq:nerr}
    \end{equation}
    and
    \begin{equation}
    	\mathrm{VERR}
    	=
    	\frac{\mathrm{FN}}
    	{\mathrm{TP}+\mathrm{FN}}.
    	\label{eq:verr}
    \end{equation}
    A higher NERR indicates stronger noise suppression, whereas a lower VERR indicates better preservation of valid events. However, either metric alone reflects only one aspect of the denoising performance.
    
    To jointly account for noise rejection and valid-event preservation, we use BACC as the primary overall metric:
    \begin{equation}
    	\mathrm{BACC}
    	=
    	\frac{1}{2}
    	\left[
    	\frac{\mathrm{TP}}{\mathrm{TP}+\mathrm{FN}}
    	+
    	\frac{\mathrm{TN}}{\mathrm{TN}+\mathrm{FP}}
    	\right].
    	\label{eq:bacc}
    \end{equation}
    Equivalently,
    \begin{equation}
    	\mathrm{BACC}
    	=
    	\frac{1}{2}
    	\left(
    	1-\mathrm{VERR}+\mathrm{NERR}
    	\right).
    	\label{eq:bacc_nerr_verr}
    \end{equation}
    Therefore, BACC assigns equal importance to valid-event preservation and noise rejection, making it suitable for evaluating the overall trade-off between the two objectives.
    
    We additionally report the F1 score:
    \begin{equation}
    	\mathrm{F1}
    	=
    	\frac{2\mathrm{TP}}
    	{2\mathrm{TP}+\mathrm{FP}+\mathrm{FN}}.
    	\label{eq:f1}
    \end{equation}
    F1 reflects the balance between the reliability of retained events and the preservation of signal events. However, it does not explicitly account for TN and may therefore provide an incomplete characterization of noise suppression when the proportions of signal and noise events vary substantially.

    In addition to these metrics, we further use AUC to evaluate the separability between signal and noise events achieved by P-count independently of a specific decision threshold. AUC summarizes event-ranking quality across decision boundaries, with a higher value indicating better separation between signal and noise events.
    
    \subsubsection{Datasets and Evaluation Sequences}
    \label{sec:datasets}
    
    We conduct conventional denoising experiments on DND21 and Campus, and use ED24 and LED for additional large-scale quantitative comparisons. Our self-constructed BA-Shift dataset is used for controlled robustness tests under temporally varying BA noise and shifts in the noise-polarity distribution.
    
	DND21~\cite{STCF} contains two clean event sequences with a resolution of $346\times260$, namely \textit{driving} and \textit{hotel-bar}. The \textit{driving} sequence contains approximately 3.8 million signal events over about 6~s, with an average event rate of approximately $6\times10^5$ events/s. The \textit{hotel-bar} sequence contains approximately 0.6 million signal events over about 6~s, with an average event rate of approximately $1\times10^5$ events/s. The two sequences exhibit clearly different levels of event activity, allowing us to evaluate the stability of the method under different event-rate conditions. For each sequence, we separately add uniformly distributed random noise events corresponding to 15\%, 30\%, and 50\% of the number of signal events.

	The Campus dataset~\cite{EBF} contains two event sequences with a resolution of $346\times260$. The \textit{Campus\_sequence1} sequence contains approximately 14 million signal events over about 7~s, while \textit{Campus\_sequence2} contains approximately 21 million signal events over about 10~s. Both sequences have an average event rate of approximately $2\times10^6$ events/s, which is substantially higher than that of the DND21 sequences. In our experiments, we directly use the provided 1, 3, and 5~Hz/pixel noise variants together with their event-wise labels.

	For additional large-scale quantitative comparisons, we use
	ED24~\cite{Jiang2024EDformer} and the released test split of
	LED~\cite{Duan2024LED}.
	ED24 comprises 100 indoor and outdoor scenes with event-wise
	background-activity noise annotations under illumination-dependent
	noise conditions.
	We evaluate all 100 scenes at attenuator-control voltages of
	2.5, 3.0, and 3.5~V, resulting in 300 scene-voltage combinations.
	A higher attenuator-control voltage corresponds to lower illumination
	and generally stronger background-activity noise. Therefore, these
	three voltages represent progressively more challenging low-light
	noise conditions.
	LED is a large-scale paired real-world event-denoising dataset covering
	diverse scenes, illumination conditions, and noise levels.
	Its released test split used in our experiments contains 713 paired
	event sequences from 66 scenes.
    
    For controlled robustness testing under shifts in BA-noise statistics, we construct the BA-Shift dataset. It is generated from two color videos captured using a smartphone and converted into clean event streams using v2e~\cite{V2E}. The two event streams each have a duration of approximately 16~s and a resolution of $346\times260$, and are denoted as \textit{wait} and \textit{move}, respectively.
    The \textit{wait} sequence is recorded from a fixed viewpoint, such that the static background produces few persistent events, whereas \textit{move} is recorded under camera motion, causing the static background to generate a large number of events due to changes in the field of view. The two sequences therefore represent different scene dynamics.
    Based on these two clean event sequences, we further construct two independent evaluation subsets. BA-Shift-TV is designed to evaluate temporally varying noise. Each sequence is divided into four equal-duration segments, and three piecewise noise-intensity profiles, namely 0--10--20--30\%, 10--20--30--40\%, and 20--30--40--50\%, are applied separately. BA-Shift-PI is a subset designed to investigate how controlled shifts in the polarity distribution of BA noise affect different denoising methods. The total number of noise events is fixed at 50\% of the number of signal events, while the positive-to-negative noise-polarity ratios are set to 50:50, 70:30, and 90:10. 
    Note that the noise percentages in BA-Shift-TV are calculated separately relative to the signal events in each 4s segment, whereas the 50\% noise level in BA-Shift-PI is defined over the entire sequence. Therefore, the same temporal interval may contain different numbers of noise events in the two subsets.
    The two subsets independently evaluate temporal variation and noise-polarity distribution shifts, and the two perturbations are never applied simultaneously.

    \subsubsection{Compared Methods}
    
    We compare E-CFAR with representative event-stream denoising methods from different technical categories. BAF~\cite{BAF}, STCF~\cite{STCF}, DWF~\cite{STCF}, EBF~\cite{EBF}, PFD~\cite{PFD}, and SPIF~\cite{SPIF} mainly exploit local spatiotemporal neighborhood correlations, with EBF, PFD, and SPIF further incorporating temporal or polarity information. IETS~\cite{IETS} represents temporal event activity using time surfaces. PUGM~\cite{PUGM} formulates event denoising as an optimization problem based on probabilistic graphical modeling, whereas MLPF~\cite{QMLPF} represents a lightweight learning-based approach using a neural classifier.

    We additionally evaluate P-count with a fixed threshold as an internal baseline. P-count uses the same support statistic as E-CFAR but retains an event using the fixed decision rule $C_i\ge3$, allowing the effect of CFAR-based adaptive thresholding to be evaluated directly. For all compared methods, a single fixed parameter configuration is used across all test sequences and noise levels without sequence-specific re-tuning.

	\begin{figure*}[!t]
		\centering
		\includegraphics[width=1\linewidth]{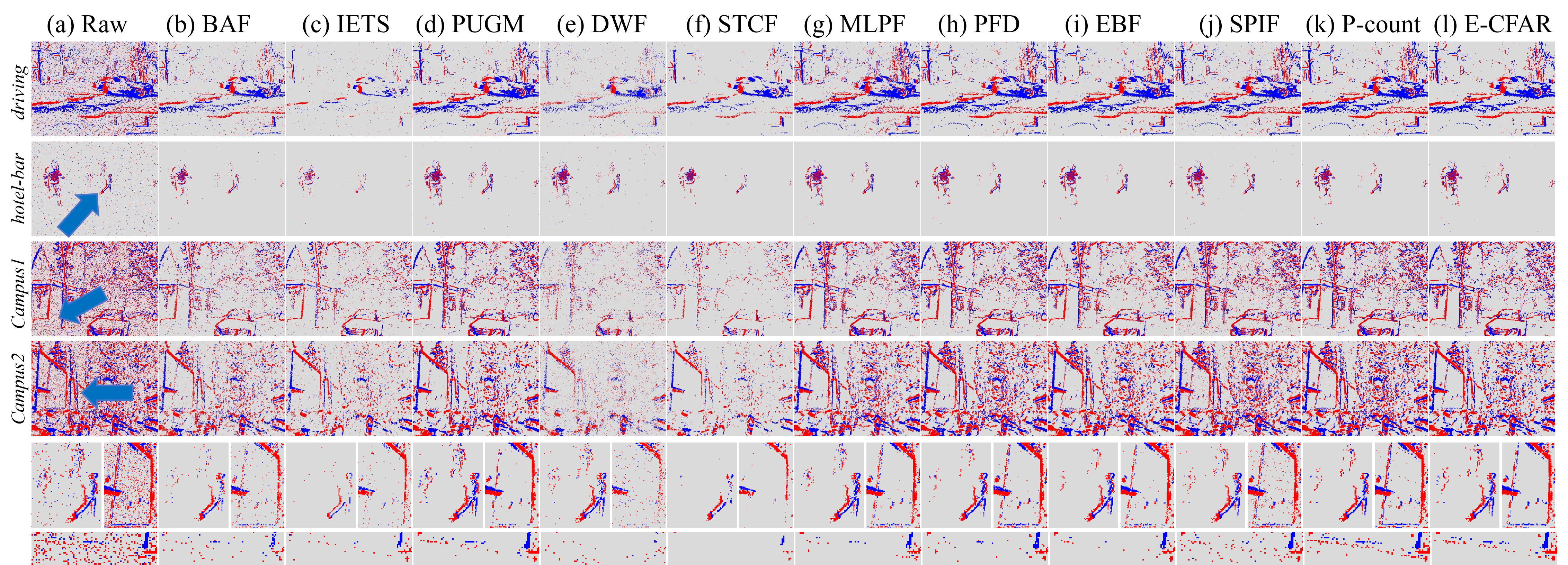}
		\caption{\textbf{Visual comparison on the DND21 and Campus datasets.} The first two rows show results on the DND21 dataset, while the last two rows show results on the Campus dataset. The labels Campus1 and Campus2 in the figure denote the \textit{Campus\_sequence1} and \textit{Campus\_sequence2} sequences, respectively. For DND21, all examples are corrupted with 50\% noise, whereas the Campus examples are evaluated under the 5~Hz noise setting. The arrows indicate the regions selected for enlarged comparison. The cropped regions correspond to the \textit{hotel-bar} sequence (upper left), the \textit{Campus\_sequence2} sequence (upper right), and the \textit{Campus\_sequence1} sequence (bottom). Best viewed enlarged.}
		\label{fig:placeholder}

		\vspace{0.5\baselineskip}
		\begin{minipage}{\textwidth}
			\makeatletter
			\def\@captype{table}
			\makeatother
			\centering
			\caption{Denoising performance on the DND21 sequences under different uniform BA-noise levels.
				The best BACC and F1 results are highlighted in orange, while the second-best results are underlined.
				Tied values at the reported precision share the same marking.}
			\label{tab:dnd21_uniform}
			\scriptsize
			\setlength{\tabcolsep}{2.4pt}
			\renewcommand{\arraystretch}{1.10}
			\resizebox{\textwidth}{!}{
				\begin{tabular}{cc|ccccccccc|cc}
					\toprule
					Noise & Metric
					& BAF & IETS & PUGM & DWF & STCF
					& MLPF & PFD & EBF & SPIF
					& P-count & E-CFAR \\
					\midrule
					
					\multicolumn{13}{c}{(a) \textit{driving}} \\
					\midrule
					
					\multirow{3}{*}{15\%}
					& BACC
					& 0.7387 & 0.5613 & 0.8184 & 0.6187 & 0.7077
					& 0.8343 & 0.8573 & 0.8571 & 0.8349
					& \underline{0.8756} & \bestcell{0.8833} \\
					
					& F1
					& 0.7216 & 0.2691 & 0.9171 & 0.5125 & 0.6240
					& \underline{0.9252} & 0.8909 & 0.9012 & 0.9036
					& 0.9181 & \bestcell{0.9443} \\
					
					& NERR/VERR
					& 0.905/0.427 & 0.966/0.844 & 0.760/0.123
					& 0.887/0.650 & 0.959/0.544 & 0.779/0.111
					& 0.899/0.184 & 0.879/0.165 & 0.824/0.154
					& 0.888/0.137 & 0.852/0.086 \\
					
					\midrule
					
					\multirow{3}{*}{30\%}
					& BACC
					& 0.7347 & 0.5598 & 0.8135 & 0.6118 & 0.7108
					& 0.8268 & 0.8543 & 0.8579 & 0.8260
					& \underline{0.8758} & \bestcell{0.8761} \\
					
					& F1
					& 0.7188 & 0.2713 & 0.8950 & 0.4930 & 0.6287
					& 0.9127 & 0.8871 & 0.8967 & 0.8929
					& \underline{0.9137} & \bestcell{0.9143} \\
					
					& NERR/VERR
					& 0.890/0.420 & 0.961/0.841 & 0.758/0.131
					& 0.885/0.662 & 0.957/0.536 & 0.752/0.098
					& 0.884/0.175 & 0.872/0.156 & 0.796/0.144
					& 0.880/0.129 & 0.880/0.128 \\
					
					\midrule
					
					\multirow{3}{*}{50\%}
					& BACC
					& 0.7298 & 0.5580 & 0.8066 & 0.6049 & 0.7149
					& 0.8103 & 0.8478 & 0.8583 & 0.8127
					& \bestcell{0.8741} & \underline{0.8711} \\
					
					& F1
					& 0.7122 & 0.2737 & 0.8666 & 0.4709 & 0.6342
					& 0.8885 & 0.8778 & 0.8891 & 0.8730
					& \bestcell{0.9053} & \underline{0.8979} \\
					
					& NERR/VERR
					& 0.871/0.411 & 0.954/0.838 & 0.755/0.142
					& 0.884/0.674 & 0.955/0.525 & 0.702/0.082
					& 0.858/0.162 & 0.860/0.144 & 0.756/0.131
					& 0.865/0.117 & 0.877/0.135 \\
					
					\midrule
					\addlinespace[2pt]
					\multicolumn{13}{c}{(b) \textit{hotel-bar}} \\
					\addlinespace[2pt]
					\midrule
					
					\multirow{3}{*}{15\%}
					& BACC
					& 0.7792 & 0.5920 & \underline{0.9557} & 0.8797 & 0.7087
					& 0.9341 & 0.9245 & 0.9204 & 0.9316
					& 0.9385 & \bestcell{0.9620} \\
					
					& F1
					& 0.7284 & 0.3162 & \bestcell{0.9863} & 0.9119 & 0.5951
					& 0.9429 & 0.9258 & 0.9224 & 0.9402
					& 0.9422 & \underline{0.9827} \\
					
					& NERR/VERR
					& 0.984/0.426 & 0.996/0.812 & 0.928/0.016
					& 0.910/0.151 & 0.993/0.576 & 0.972/0.104
					& 0.985/0.136 & 0.983/0.142 & 0.972/0.109
					& 0.984/0.107 & 0.951/0.027 \\
					
					\midrule
					
					\multirow{3}{*}{30\%}
					& BACC
					& 0.7787 & 0.5916 & \underline{0.9512} & 0.8656 & 0.7104
					& 0.9353 & 0.9252 & 0.9209 & 0.9310
					& 0.9388 & \bestcell{0.9522} \\
					
					& F1
					& 0.7279 & 0.3163 & \bestcell{0.9796} & 0.8903 & 0.5977
					& 0.9420 & 0.9254 & 0.9217 & 0.9384
					& 0.9414 & \underline{0.9764} \\
					
					& NERR/VERR
					& 0.982/0.425 & 0.995/0.812 & 0.919/0.017
					& 0.906/0.175 & 0.994/0.573 & 0.973/0.102
					& 0.986/0.135 & 0.982/0.141 & 0.970/0.108
					& 0.984/0.106 & 0.931/0.026 \\
					
					\midrule
					
					\multirow{3}{*}{50\%}
					& BACC
					& 0.7775 & 0.5910 & \underline{0.9434} & 0.8536 & 0.7120
					& 0.9367 & 0.9258 & 0.9219 & 0.9305
					& 0.9396 & \bestcell{0.9556} \\
					
					& F1
					& 0.7265 & 0.3161 & \bestcell{0.9679} & 0.8684 & 0.6003
					& 0.9410 & 0.9247 & 0.9211 & 0.9358
					& 0.9407 & \underline{0.9621} \\
					
					& NERR/VERR
					& 0.978/0.423 & 0.994/0.812 & 0.904/0.017
					& 0.902/0.195 & 0.994/0.570 & 0.973/0.099
					& 0.985/0.134 & 0.983/0.139 & 0.967/0.106
					& 0.984/0.105 & 0.971/0.059 \\
					
					\bottomrule
				\end{tabular}
			}
		\end{minipage}

	\end{figure*}
	
	\begin{table*}[t]
		\centering
		\caption{Denoising performance on the Campus sequences under different BA-noise levels.
			The best BACC and F1 results are highlighted in orange, while the second-best results are underlined.
			Tied values at the reported precision share the same marking.}
		\label{tab:campus}
		\scriptsize
		\setlength{\tabcolsep}{2.4pt}
		\renewcommand{\arraystretch}{1.10}
		\resizebox{\textwidth}{!}{
			\begin{tabular}{cc|ccccccccc|cc}
				\toprule
				Noise & Metric
				& BAF & IETS & PUGM & DWF & STCF
				& MLPF & PFD & EBF & SPIF
				& P-count & E-CFAR \\
				\midrule
				
				\multicolumn{13}{c}{(a) \textit{Campus\_sequence1}} \\
				\midrule
				
				\multirow{3}{*}{1 Hz/pixel}
				& BACC
				& 0.6236 & 0.5383 & 0.7304 & 0.5659 & 0.7021
				& 0.6937 & 0.8085 & 0.8029 & 0.7070
				& \underline{0.8273} & \bestcell{0.8317} \\
				
				& F1
				& 0.6363 & 0.2589 & 0.8525 & 0.3929 & 0.7164
				& \bestcell{0.9658} & 0.9442 & 0.9577 & 0.9251
				& \underline{0.9640} & 0.9526 \\
				
				& NERR/VERR
				& 0.776/0.529 & 0.927/0.851 & 0.708/0.247 & 0.886/0.754
				& 0.842/0.438 & 0.429/0.042 & 0.711/0.094
				& 0.673/0.067 & 0.535/0.121
				& 0.712/0.057 & 0.743/0.080 \\
				
				\midrule
				
				\multirow{3}{*}{3 Hz/pixel}
				& BACC
				& 0.6199 & 0.5358 & 0.7260 & 0.5622 & 0.7045
				& 0.6703 & 0.7845 & 0.7967 & 0.6892
				& \underline{0.8189} & \bestcell{0.8321} \\
				
				& F1
				& 0.6411 & 0.2627 & 0.8325 & 0.3885 & 0.7207
				& 0.9423 & 0.9305 & \underline{0.9460} & 0.9111
				& \bestcell{0.9532} & 0.9340 \\
				
				& NERR/VERR
				& 0.752/0.512 & 0.919/0.847 & 0.710/0.258 & 0.879/0.755
				& 0.833/0.424 & 0.372/0.032 & 0.658/0.089
				& 0.653/0.059 & 0.482/0.103
				& 0.688/0.050 & 0.759/0.095 \\
				
				\midrule
				
				\multirow{3}{*}{5 Hz/pixel}
				& BACC
				& 0.6161 & 0.5300 & 0.7218 & 0.5611 & 0.7074
				& 0.6264 & 0.7505 & 0.7719 & 0.6551
				& \underline{0.7899} & \bestcell{0.8398} \\
				
				& F1
				& 0.6433 & 0.2632 & 0.8128 & 0.3847 & 0.7242
				& 0.9126 & 0.9102 & \underline{0.9285} & 0.8890
				& \bestcell{0.9357} & 0.9191 \\
				
				& NERR/VERR
				& 0.728/0.496 & 0.905/0.845 & 0.714/0.270 & 0.877/0.755
				& 0.824/0.409 & 0.273/0.020 & 0.586/0.085
				& 0.597/0.053 & 0.399/0.089
				& 0.624/0.045 & 0.788/0.108 \\
				
				\midrule
				\addlinespace[2pt]
				\multicolumn{13}{c}{(b) \textit{Campus\_sequence2}} \\
				\addlinespace[2pt]
				\midrule
				
				\multirow{3}{*}{1 Hz/pixel}
				& BACC
				& 0.6070 & 0.5313 & 0.7065 & 0.5464 & 0.6853
				& 0.6632 & 0.7937 & 0.7903 & 0.6872
				& \underline{0.8159} & \bestcell{0.8244} \\
				
				& F1
				& 0.6257 & 0.2495 & 0.8292 & 0.3459 & 0.7061
				& \underline{0.9652} & 0.9441 & 0.9601 & 0.9315
				& \bestcell{0.9666} & 0.9338 \\
				
				& NERR/VERR
				& 0.754/0.540 & 0.920/0.857 & 0.696/0.283 & 0.883/0.790
				& 0.821/0.450 & 0.369/0.042 & 0.681/0.094
				& 0.643/0.063 & 0.484/0.109
				& 0.684/0.052 & 0.764/0.115 \\
				
				\midrule
				
				\multirow{3}{*}{3 Hz/pixel}
				& BACC
				& 0.6031 & 0.5273 & 0.7020 & 0.5436 & 0.6872
				& 0.6296 & 0.7601 & 0.7780 & 0.6616
				& \underline{0.8011} & \bestcell{0.8238} \\
				
				& F1
				& 0.6312 & 0.2529 & 0.8089 & 0.3422 & 0.7106
				& 0.9417 & 0.9297 & \underline{0.9473} & 0.9154
				& \bestcell{0.9546} & 0.9165 \\
				
				& NERR/VERR
				& 0.729/0.523 & 0.908/0.854 & 0.699/0.295 & 0.878/0.790
				& 0.810/0.436 & 0.289/0.030 & 0.608/0.088
				& 0.612/0.056 & 0.417/0.093
				& 0.648/0.046 & 0.778/0.130 \\
				
				\midrule
				
				\multirow{3}{*}{5 Hz/pixel}
				& BACC
				& 0.5998 & 0.5234 & 0.6977 & 0.5427 & 0.6892
				& 0.5945 & 0.7286 & 0.7592 & 0.6360
				& \underline{0.7771} & \bestcell{0.8231} \\
				
				& F1
				& 0.6343 & 0.2556 & 0.7893 & 0.3390 & 0.7142
				& 0.9124 & 0.9101 & \underline{0.9310} & 0.8945
				& \bestcell{0.9382} & 0.9014 \\
				
				& NERR/VERR
				& 0.706/0.507 & 0.897/0.850 & 0.702/0.307 & 0.876/0.791
				& 0.799/0.421 & 0.210/0.021 & 0.541/0.084
				& 0.568/0.049 & 0.352/0.080
				& 0.595/0.041 & 0.789/0.143 \\
				
				\bottomrule
			\end{tabular}
		}
	\end{table*}
	
	\begin{table}[ht]
		\centering
		\caption{Quantitative denoising performance on the LED test set
			and ED24 at three attenuator-control voltages.
			Results are reported as sequence-wise arithmetic means.
			The best results in each column are highlighted in orange,
			while the second-best results are underlined.}
		\label{tab:ed24_led}
		\scriptsize
		\setlength{\tabcolsep}{1.2pt}
		\renewcommand{\arraystretch}{1.10}
		
			\begin{tabular*}{\columnwidth}
				{@{\extracolsep{\fill}}l|cc|cccccc@{}}
				\toprule
				& \multicolumn{2}{c|}{LED}
				& \multicolumn{6}{c}{ED24} \\
				\cmidrule(lr){2-3}
				\cmidrule(lr){4-9}
				
				Method
				& \multicolumn{2}{c|}{Test set}
				& \multicolumn{2}{c}{2.5~V}
				& \multicolumn{2}{c}{3.0~V}
				& \multicolumn{2}{c}{3.5~V} \\
				
				& BACC & F1
				& BACC & F1
				& BACC & F1
				& BACC & F1 \\
				\midrule
				
				BAF
				& 0.7827 & 0.7804
				& 0.7881 & 0.7383
				& 0.7840 & 0.7227
				& 0.7825 & 0.7154 \\
				
				IETS
				& 0.5620 & 0.2588
				& 0.5885 & 0.3189
				& 0.5896 & 0.3186
				& 0.5899 & 0.3185 \\
				
				PUGM
				& 0.6412 & 0.4087
				& 0.8544 & 0.8632
				& 0.8380 & 0.8080
				& 0.8319 & 0.7864 \\
				
				DWF
				& 0.6349 & 0.5512
				& 0.7593 & 0.7180
				& 0.7502 & 0.6730
				& 0.7469 & 0.6570 \\
				
				STCF
				& 0.6285 & 0.3948
				& 0.6836 & 0.5114
				& 0.6862 & 0.5163
				& 0.6873 & 0.5182 \\
				
				MLPF
				& 0.7525 & 0.6763
				& 0.8529 & 0.8408
				& 0.8560 & 0.8408
				& 0.8570 & 0.8401 \\
				
				PFD
				& 0.7824 & 0.7332
				& 0.8550 & 0.8288
				& 0.8560 & 0.8285
				& 0.8561 & 0.8275 \\
				
				EBF
				& 0.7657 & 0.7069
				& 0.8620 & 0.8381
				& 0.8640 & 0.8384
				& 0.8647 & 0.8382 \\
				
				SPIF
				& \underline{0.8116} & \bestcell{0.8958}
				& 0.8731 & \underline{0.8700}
				& 0.8678 & 0.8498
				& 0.8654 & 0.8396 \\
				
				P-count
				& 0.8109 & 0.8038
				& \underline{0.8777} & 0.8665
				& \underline{0.8811} & \underline{0.8638}
				& \underline{0.8819} & \underline{0.8622} \\
				
				E-CFAR
				& \bestcell{0.8284} & \underline{0.8713}
				& \bestcell{0.8921} & \bestcell{0.8932}
				& \bestcell{0.8971} & \bestcell{0.8867}
				& \bestcell{0.8956} & \bestcell{0.8777} \\
				
				\bottomrule
			\end{tabular*}
	\end{table}

    \begin{figure*}[!t]
        \centering
        \includegraphics[width=1\linewidth]{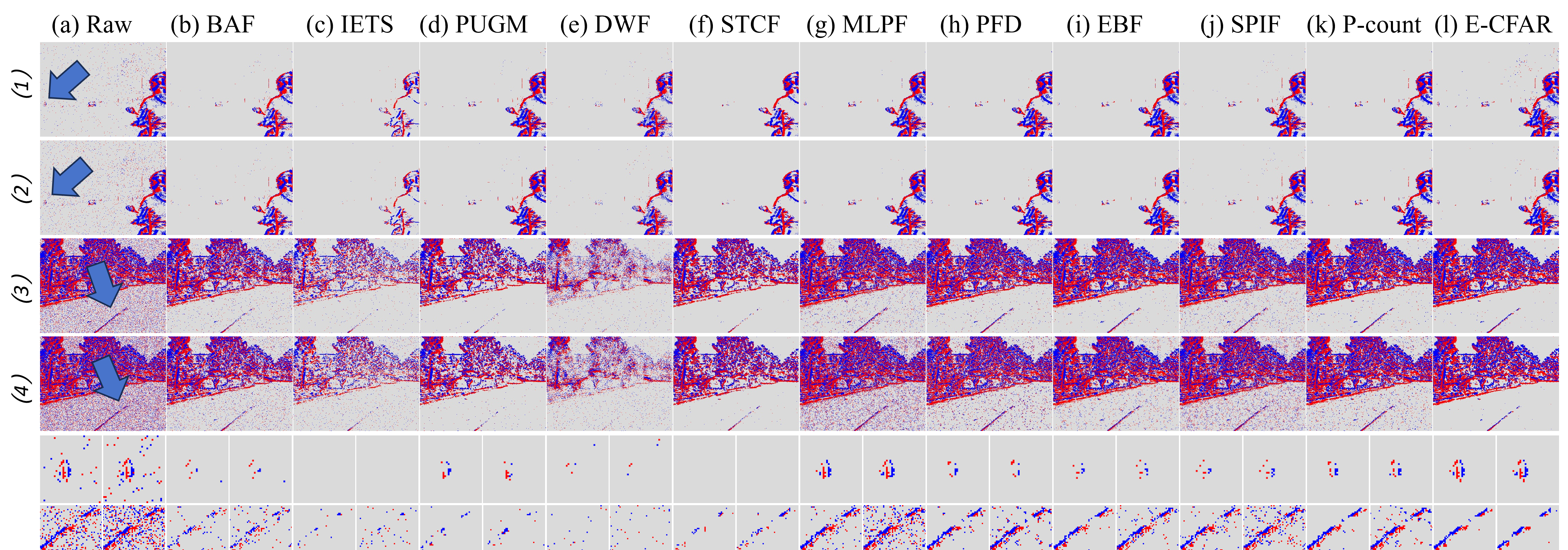}
        \caption{\textbf{Visual comparison on BA-Shift-TV.} Sequences (1) and (2) are from the \textit{wait} sequence with noise-level transitions of 0--10--20--30\% and 20--30--40--50\%, respectively, while sequences (3) and (4) are from the \textit{move} sequence under the corresponding settings. The arrows in the Raw column indicate the cropped regions used for detailed comparison. The four enlarged regions at the bottom are arranged as sequence (1) at the upper left, (2) at the upper right, (3) at the lower left, and (4) at the lower right. Best viewed enlarged.}
        \label{fig:TVBA}

		\vspace{0.5\baselineskip}
		\begin{minipage}{\textwidth}
		\makeatletter
		\def\@captype{table}
		\makeatother
		\centering
		\caption{Denoising performance under temporally varying BA-noise profiles.
			The best BACC and F1 results are highlighted in orange, while the second-best results are underlined.
			Tied values at the reported precision share the same marking.}
		\label{tab:bashift_tv}
		\scriptsize
		\setlength{\tabcolsep}{2.4pt}
		\renewcommand{\arraystretch}{1.10}
		\resizebox{\textwidth}{!}{
		\begin{tabular}{cc|ccccccccc|cc}
			\toprule
			Noise Profile & Metric
			& BAF & IETS & PUGM & DWF & STCF
			& MLPF & PFD & EBF & SPIF
			& P-count & E-CFAR \\
			\midrule
			
			\multicolumn{13}{c}{(a) \textit{wait}} \\
			\midrule
			
			\multirow{3}{*}{0--10--20--30\%}
			& BACC
			& 0.8611 & 0.5690 & 0.9046 & 0.8304 & 0.8273
			& 0.9046 & 0.8842 & 0.8949 & 0.9050
			& \underline{0.9158} & \bestcell{0.9300} \\
			
			& F1
			& 0.8600 & 0.2611 & \underline{0.9506} & 0.8530 & 0.8007
			& 0.9171 & 0.8826 & 0.8969 & 0.9217
			& 0.9227 & \bestcell{0.9507} \\
			
			& NERR/VERR
			& 0.962/0.240 & 0.987/0.849 & 0.883/0.074
			& 0.904/0.243 & 0.985/0.330 & 0.955/0.146
			& 0.975/0.206 & 0.972/0.183 & 0.947/0.137
			& 0.970/0.139 & 0.944/0.084 \\
			
			\midrule
			
			\multirow{3}{*}{10--20--30--40\%}
			& BACC
			& 0.8597 & 0.5684 & 0.8994 & 0.8243 & 0.8283
			& 0.9054 & 0.8839 & 0.8959 & 0.9033
			& \underline{0.9163} & \bestcell{0.9257} \\
			
			& F1
			& 0.8584 & 0.2610 & \bestcell{0.9431} & 0.8411 & 0.8012
			& 0.9164 & 0.8815 & 0.8966 & 0.9192
			& 0.9219 & \underline{0.9423} \\
			
			& NERR/VERR
			& 0.959/0.239 & 0.986/0.849 & 0.874/0.075
			& 0.902/0.254 & 0.985/0.329 & 0.954/0.143
			& 0.974/0.206 & 0.973/0.181 & 0.942/0.135
			& 0.970/0.138 & 0.947/0.095 \\
			
			\midrule
			
			\multirow{3}{*}{20--30--40--50\%}
			& BACC
			& 0.8581 & 0.5675 & 0.8954 & 0.8192 & 0.8291
			& 0.9054 & 0.8832 & 0.8965 & 0.9013
			& \underline{0.9167} & \bestcell{0.9230} \\
			
			& F1
			& 0.8563 & 0.2608 & \underline{0.9350} & 0.8307 & 0.8015
			& 0.9151 & 0.8797 & 0.8962 & 0.9162
			& 0.9210 & \bestcell{0.9390} \\
			
			& NERR/VERR
			& 0.954/0.238 & 0.984/0.849 & 0.867/0.076
			& 0.900/0.262 & 0.986/0.328 & 0.951/0.140
			& 0.973/0.206 & 0.972/0.179 & 0.936/0.133
			& 0.970/0.136 & 0.940/0.094 \\
			
			\midrule
			\addlinespace[2pt]
			\multicolumn{13}{c}{(b) \textit{move}} \\
			\addlinespace[2pt]
			\midrule
			
			\multirow{3}{*}{0--10--20--30\%}
			& BACC
			& 0.7638 & 0.5515 & 0.8289 & 0.6708 & 0.7844
			& 0.7598 & 0.8080 & 0.8265 & 0.7744
			& \underline{0.8413} & \bestcell{0.8645} \\
			
			& F1
			& 0.8364 & 0.2916 & 0.9081 & 0.6150 & 0.8120
			& 0.9385 & 0.9140 & 0.9313 & 0.9316
			& \underline{0.9444} & \bestcell{0.9514} \\
			
			& NERR/VERR
			& 0.774/0.246 & 0.930/0.827 & 0.788/0.130
			& 0.887/0.545 & 0.866/0.297 & 0.550/0.030
			& 0.725/0.109 & 0.731/0.078 & 0.602/0.053
			& 0.738/0.055 & 0.778/0.049 \\
			
			\midrule
			
			\multirow{3}{*}{10--20--30--40\%}
			& BACC
			& 0.7611 & 0.5497 & 0.8265 & 0.6674 & 0.7892
			& 0.7343 & 0.7938 & 0.8222 & 0.7615
			& \underline{0.8332} & \bestcell{0.8720} \\
			
			& F1
			& 0.8282 & 0.2907 & 0.8949 & 0.6047 & 0.8118
			& 0.9130 & 0.8958 & 0.9198 & 0.9120
			& \underline{0.9314} & \bestcell{0.9381} \\
			
			& NERR/VERR
			& 0.762/0.240 & 0.925/0.826 & 0.789/0.137
			& 0.886/0.551 & 0.866/0.288 & 0.495/0.026
			& 0.699/0.112 & 0.717/0.073 & 0.572/0.049
			& 0.717/0.051 & 0.807/0.063 \\
			
			\midrule
			
			\multirow{3}{*}{20--30--40--50\%}
			& BACC
			& 0.7568 & 0.5472 & \underline{0.8228} & 0.6648 & 0.7919
			& 0.7047 & 0.7734 & 0.8112 & 0.7439
			& 0.8197 & \bestcell{0.8711} \\
			
			& F1
			& 0.8188 & 0.2893 & 0.8815 & 0.5958 & 0.8108
			& 0.8831 & 0.8734 & 0.9049 & 0.8891
			& \underline{0.9150} & \bestcell{0.9241} \\
			
			& NERR/VERR
			& 0.748/0.234 & 0.920/0.825 & 0.788/0.143
			& 0.885/0.555 & 0.863/0.280 & 0.433/0.023
			& 0.663/0.116 & 0.690/0.067 & 0.532/0.044
			& 0.686/0.047 & 0.819/0.077 \\
			
			\bottomrule
		\end{tabular}
		}
		\end{minipage}
	\end{figure*}

    \begin{figure*}[!t]
        \centering
        \includegraphics[width=1\linewidth]{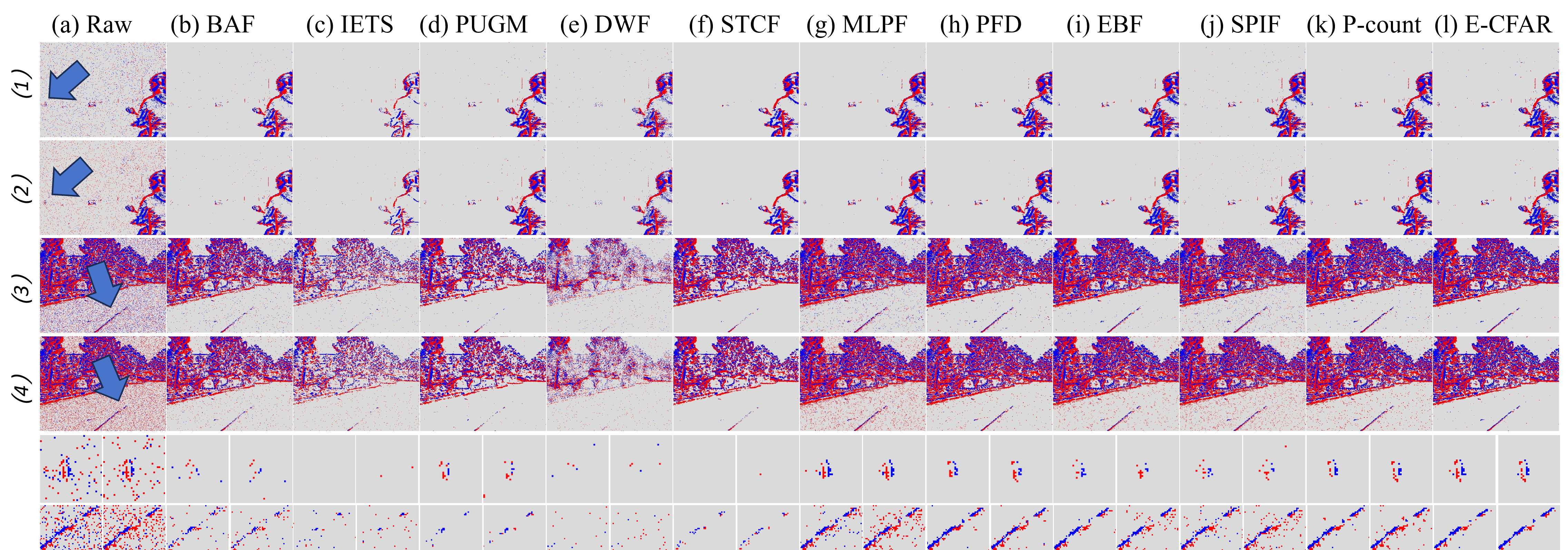}
        \caption{\textbf{Visual comparison on BA-Shift-PI.} Sequences (1) and (2) are from the \textit{wait} sequence with positive-to-negative polarity ratios of 50:50 and 90:10, respectively, while sequences (3) and (4) are from the \textit{move} sequence under the corresponding polarity settings. The arrows in the Raw column indicate the cropped regions used for detailed comparison. The four enlarged regions at the bottom are arranged as sequence (1) at the upper left, (2) at the upper right, (3) at the lower left, and (4) at the lower right. Best viewed enlarged.}
        \label{fig:PIBA}

		\vspace{0.5\baselineskip}
		\begin{minipage}{\textwidth}
		\makeatletter
		\def\@captype{table}
		\makeatother
		\centering
		\caption{Denoising performance under controlled noise-polarity distribution shifts with the total noise level fixed at 50\%.
			The positive-to-negative noise ratios are set to 50:50, 70:30, and 90:10.
			The best BACC and F1 results are highlighted in orange, while the second-best results are underlined.
			Tied values at the reported precision share the same marking.}
		\label{tab:bashift_pi}
		\scriptsize
		\setlength{\tabcolsep}{2.4pt}
		\renewcommand{\arraystretch}{1.10}
		\resizebox{\textwidth}{!}{
			\begin{tabular}{cc|ccccccccc|cc}
				\toprule
				Pos.:Neg. & Metric
				& BAF & IETS & PUGM & DWF & STCF
				& MLPF & PFD & EBF & SPIF
				& P-count & E-CFAR \\
				\midrule
				
				\multicolumn{13}{c}{(a) \textit{wait}} \\
				\midrule
				
				\multirow{3}{*}{50:50}
				& BACC
				& 0.8604 & 0.5684 & 0.8890 & 0.8164 & 0.8307
				& 0.9091 & 0.8859 & 0.8991 & 0.9050
				& \underline{0.9193} & \bestcell{0.9233} \\
				
				& F1
				& 0.8553 & 0.2611 & \underline{0.9244} & 0.8224 & 0.8019
				& 0.9151 & 0.8802 & 0.8963 & 0.9151
				& 0.9210 & \bestcell{0.9337} \\
				
				& NERR/VERR
				& 0.958/0.237 & 0.986/0.849 & 0.857/0.079
				& 0.899/0.266 & 0.988/0.327 & 0.956/0.138
				& 0.977/0.205 & 0.976/0.178 & 0.942/0.132
				& 0.974/0.135 & 0.949/0.102 \\
				
				\midrule
				
				\multirow{3}{*}{70:30}
				& BACC
				& 0.8604 & 0.5679 & 0.8892 & 0.8166 & 0.8308
				& 0.9100 & 0.8860 & 0.8988 & 0.9029
				& \underline{0.9189} & \bestcell{0.9200} \\
				
				& F1
				& 0.8553 & 0.2609 & \underline{0.9245} & 0.8225 & 0.8019
				& 0.9162 & 0.8802 & 0.8962 & 0.9141
				& 0.9208 & \bestcell{0.9320} \\
				
				& NERR/VERR
				& 0.958/0.237 & 0.985/0.849 & 0.858/0.079
				& 0.900/0.266 & 0.988/0.327 & 0.956/0.136
				& 0.977/0.205 & 0.976/0.178 & 0.938/0.132
				& 0.973/0.135 & 0.942/0.102 \\
				
				\midrule
				
				\multirow{3}{*}{90:10}
				& BACC
				& 0.8605 & 0.5659 & 0.8893 & 0.8166 & 0.8308
				& 0.9095 & 0.8855 & 0.8979 & 0.8970
				& \underline{0.9173} & \bestcell{0.9243} \\
				
				& F1
				& 0.8553 & 0.2606 & \underline{0.9246} & 0.8225 & 0.8019
				& 0.9167 & 0.8800 & 0.8957 & 0.9112
				& 0.9200 & \bestcell{0.9290} \\
				
				& NERR/VERR
				& 0.958/0.237 & 0.981/0.849 & 0.858/0.079
				& 0.899/0.266 & 0.988/0.327 & 0.953/0.134
				& 0.976/0.205 & 0.974/0.178 & 0.926/0.132
				& 0.970/0.135 & 0.967/0.118 \\
				
				\midrule
				\addlinespace[2pt]
				\multicolumn{13}{c}{(b) \textit{move}} \\
				\addlinespace[2pt]
				\midrule
				
				\multirow{3}{*}{50:50}
				& BACC
				& 0.7867 & 0.5570 & 0.8255 & 0.6612 & 0.8151
				& 0.7859 & 0.8363 & 0.8686 & 0.8066
				& \underline{0.8761} & \bestcell{0.8931} \\
				
				& F1
				& 0.8213 & 0.2908 & 0.8755 & 0.5844 & 0.8135
				& 0.8980 & 0.8920 & 0.9194 & 0.8995
				& \bestcell{0.9288} & \underline{0.9285} \\
				
				& NERR/VERR
				& 0.811/0.237 & 0.939/0.825 & 0.791/0.140
				& 0.886/0.564 & 0.916/0.285 & 0.590/0.018
				& 0.778/0.106 & 0.802/0.065 & 0.655/0.041
				& 0.797/0.045 & 0.858/0.072 \\
				
				\midrule
				
				\multirow{3}{*}{70:30}
				& BACC
				& 0.7867 & 0.5548 & 0.8257 & 0.6611 & 0.8152
				& 0.7600 & 0.8341 & 0.8521 & 0.7952
				& \underline{0.8615} & \bestcell{0.8953} \\
				
				& F1
				& 0.8213 & 0.2905 & 0.8756 & 0.5844 & 0.8136
				& 0.8882 & 0.8909 & 0.9117 & 0.8947
				& \underline{0.9223} & \bestcell{0.9288} \\
				
				& NERR/VERR
				& 0.811/0.237 & 0.934/0.824 & 0.791/0.140
				& 0.886/0.564 & 0.916/0.285 & 0.536/0.016
				& 0.774/0.106 & 0.770/0.066 & 0.632/0.041
				& 0.768/0.045 & 0.865/0.074 \\
				
				\midrule
				
				\multirow{3}{*}{90:10}
				& BACC
				& 0.7866 & 0.5481 & 0.8255 & 0.6612 & 0.8151
				& 0.7126 & \underline{0.8268} & 0.8054 & 0.7617
				& 0.8211 & \bestcell{0.8962} \\
				
				& F1
				& 0.8213 & 0.2890 & 0.8755 & 0.5844 & 0.8136
				& 0.8702 & 0.8875 & 0.8908 & 0.8808
				& \underline{0.9044} & \bestcell{0.9317} \\
				
				& NERR/VERR
				& 0.810/0.237 & 0.921/0.824 & 0.791/0.140
				& 0.886/0.564 & 0.915/0.285 & 0.439/0.014
				& 0.760/0.106 & 0.679/0.068 & 0.565/0.042
				& 0.688/0.046 & 0.859/0.066 \\
				
				\bottomrule
			\end{tabular}
		}
		\end{minipage}
	\end{figure*}

    \subsection{Denoising Experiments on DND21 and Campus}

    To comprehensively evaluate the performance of the proposed method, we conduct both qualitative visual comparisons and quantitative evaluations using objective metrics. Fig.~\ref{fig:placeholder} presents visual comparisons of different methods on the tested sequences from the DND21 and Campus datasets. The raw noisy event streams exhibit substantial variations in event activity and BA-noise distributions across different sequences, highlighting the challenges of event denoising under diverse scene characteristics and event-density conditions.
    
    In the \textit{hotel-bar} sequence, both signal and noise events are relatively sparse, requiring denoising methods to suppress background noise while preserving weak event structures. As shown in the figure, most methods are able to preserve the dense event structures associated with the foreground person relatively well. Such regions typically exhibit high event density and strong local spatiotemporal support, making signal events relatively easier to distinguish from background noise. However, a closer examination of the enlarged region in \textit{hotel-bar} reveals that, in areas where signal events are relatively sparse, different methods generally face a trade-off between signal-event preservation and background-noise suppression. For example, although IETS, STCF, EBF, and P-count remove part of the background noise, they also incorrectly discard some sparse signal events, resulting in varying degrees of loss of locally valid event structures.
    
    The Campus dataset generally exhibits a higher event density. In the enlarged region of \textit{Campus\_sequence1}, BAF, IETS, STCF and EBF suppress part of the background noise, but at the same time remove some genuine event structures, while residual noise events remain in the denoised outputs.
    The \textit{Campus\_sequence2} sequence further illustrates the adaptability of different methods in high-event-rate scenarios. Although some methods are able to suppress part of the background noise, their performance varies under different event-density conditions. For example, PFD and EBF excessively remove valid events in relatively sparse event regions, as observed in the corresponding areas of \textit{hotel-bar} and \textit{Campus\_sequence1}, while residual noise remains in the enlarged region of \textit{Campus\_sequence2}.
    In contrast, E-CFAR preserves event structures more consistently across different levels of event activity. Particularly in the enlarged region of \textit{hotel-bar}, E-CFAR preserves more complete valid event structures than P-count with a fixed threshold. Meanwhile, in the enlarged region of \textit{Campus\_sequence2}, E-CFAR leaves less residual noise. These results demonstrate that the adaptive threshold based on background noise estimation achieves a better balance between valid event preservation and noise suppression, thereby improving robustness under complex BA noise conditions.

    Tables~\ref{tab:dnd21_uniform} and~\ref{tab:campus} present quantitative comparisons on the DND21 and Campus datasets under different BA-noise levels. Overall, different methods exhibit noticeable performance variations across different scenes and noise intensities, indicating that changes in the spatiotemporal distribution of BA noise affect event classification performance. For example, some methods achieve lower VERR on specific sequences, indicating better signal-event preservation, but this may come at the cost of reduced NERR. Conversely, methods with higher NERR may exhibit increased VERR, making it difficult to simultaneously optimize noise suppression and signal-event preservation. Such performance variations suggest that existing approaches may have limited adaptability to BA-noise changes under different background-activity conditions.

	We further focus on the comparison between fixed-threshold P-count and E-CFAR. As shown in Table~\ref{tab:dnd21_uniform}, the two methods achieve similar BACC values on the \textit{driving} sequence, with P-count obtaining a higher BACC under 50\% added noise. On the \textit{hotel-bar} sequence, however, E-CFAR achieves higher BACC values at all three noise levels, with a more pronounced performance gap. A comparison with Table~\ref{tab:campus} further reveals that, on DND21, P-count with the current fixed threshold achieves NERR values comparable to or higher than those of E-CFAR. On Campus, in contrast, P-count yields lower NERR values than E-CFAR under all six test conditions, with substantially larger differences. 
	
	These results indicate that the noise suppression performance of a single fixed threshold varies considerably across scenes. By adapting its decision threshold to the estimated background state, E-CFAR achieves higher BACC values under all tested conditions on \textit{hotel-bar} and Campus, demonstrating its advantage in balancing noise suppression and valid-event preservation across different event activity levels and noise conditions.

  \subsection{Quantitative Evaluation on ED24 and LED}
	
	We additionally evaluate all compared methods on ED24 and LED to provide a larger-scale quantitative comparison. Table~\ref{tab:ed24_led} reports results on the 713 LED test sequences from 66 scenes and on all 100 ED24 scenes at
	attenuator-control voltages of 2.5, 3.0, and 3.5~V. For each method, BACC and F1 are first computed separately for each sequence and then averaged with equal weight over the LED test sequences or the 100 ED24 sequences at each voltage.
	As shown in Table~\ref{tab:ed24_led}, E-CFAR achieves the highest mean
	BACC on LED, reaching 0.8284, and the second-highest mean F1 of 0.8713,
	behind SPIF. On ED24, E-CFAR achieves the highest mean BACC and F1 at
	each of the three reported voltages. Its mean BACC ranges from 0.8921
	to 0.8971, while its mean F1 reaches 0.8932, 0.8867, and 0.8777 at
	2.5, 3.0, and 3.5~V, respectively. These results demonstrate that
	E-CFAR provides a favorable balance between noise suppression and
	signal preservation on LED and consistently outperforms the compared
	methods in both metrics under the three reported ED24 voltage
	conditions.

    \subsection{Additional Experiments}
    \begin{figure*}[!t]
	\centering
	\subfloat[Past and future temporal windows\label{fig:pcount-parameter-sweep}]{%
		\makebox[0.30\textwidth][c]{%
			\includegraphics[height=0.235\textwidth]{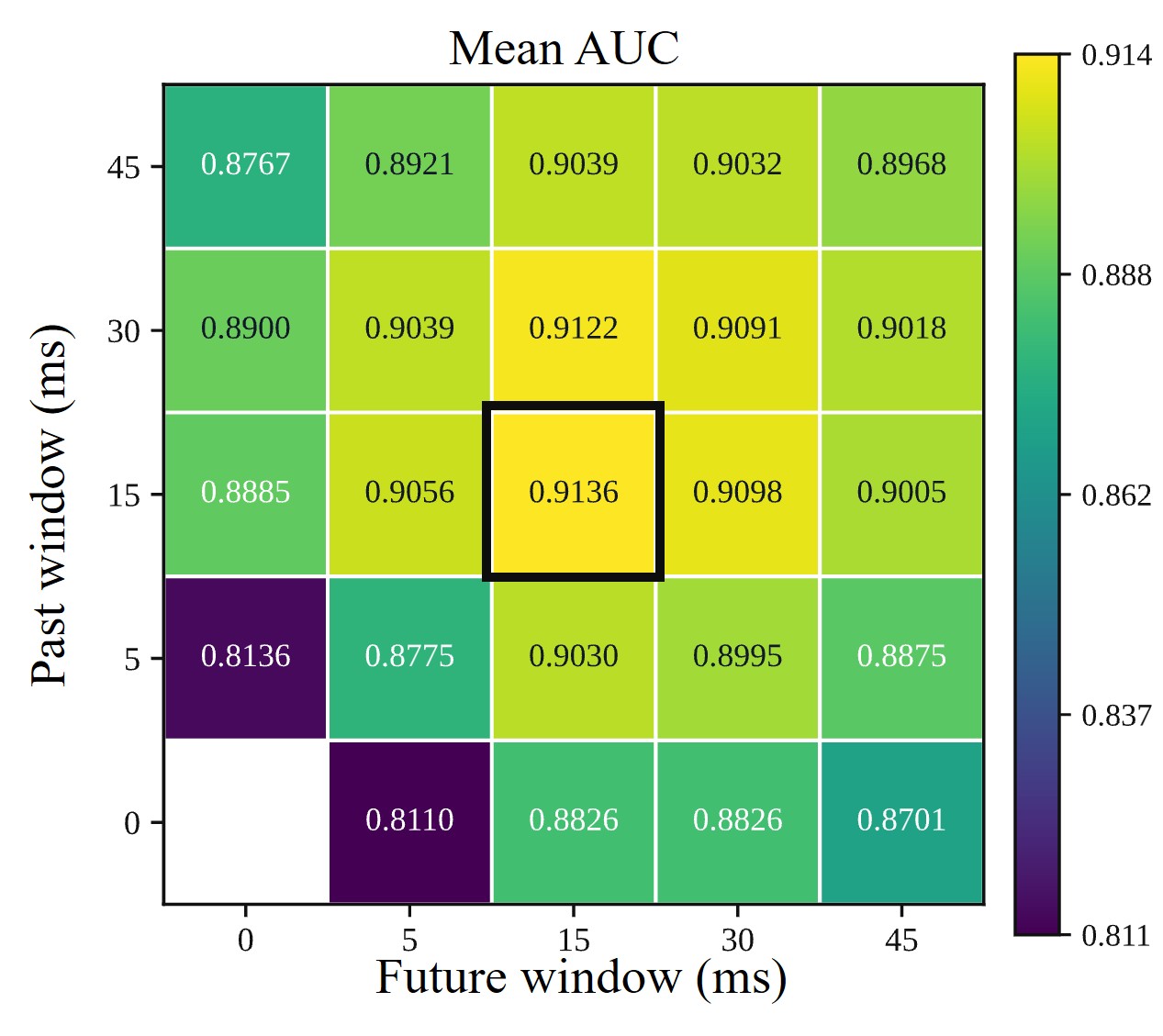}}}%
	\hfill
	\subfloat[Temporal and spatial resolution\label{fig:ecfar-parameter-resolution}]{%
		\makebox[0.30\textwidth][c]{%
			\includegraphics[height=0.235\textwidth]{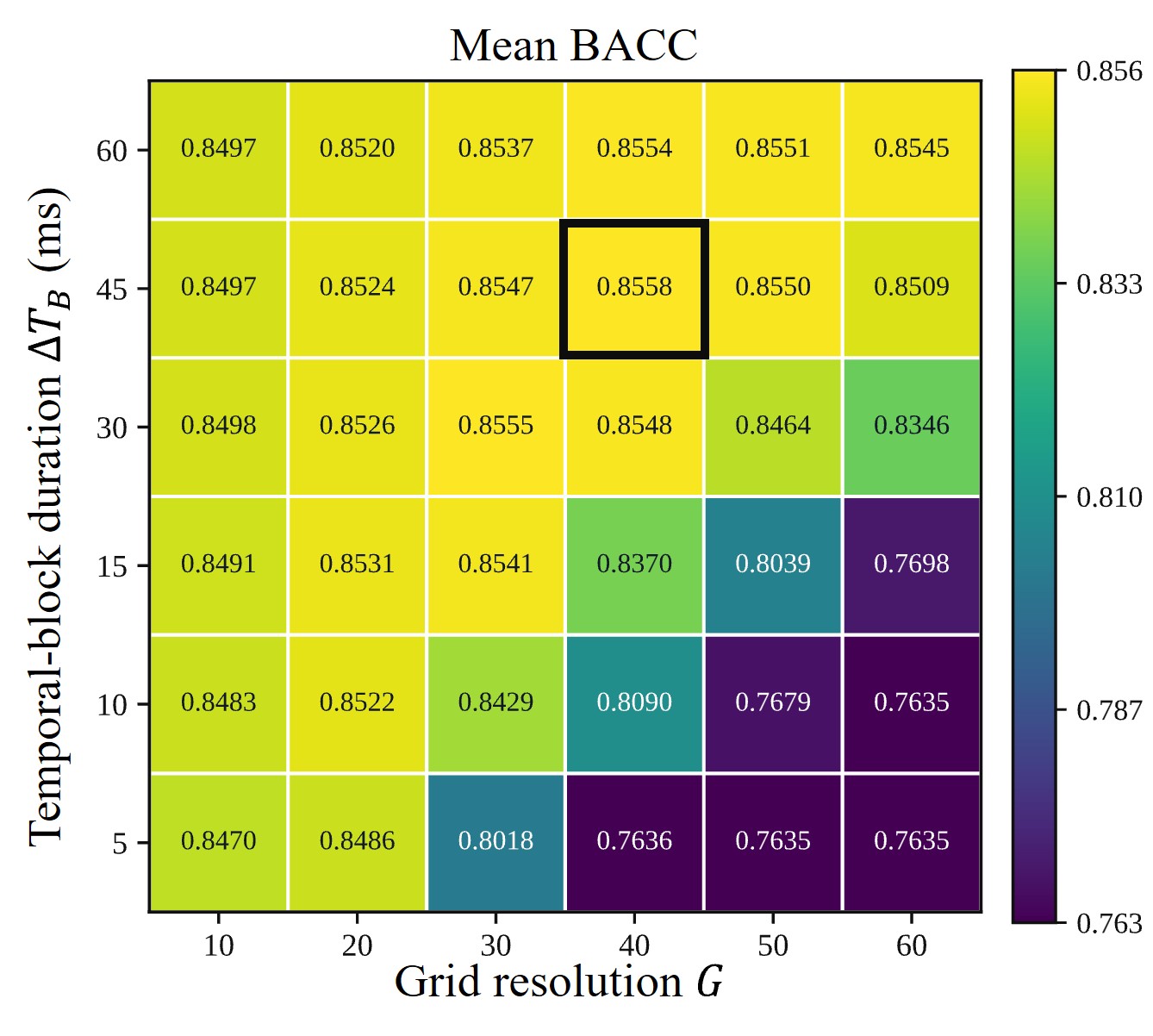}}}%
	\hfill
	\subfloat[Reference fraction\label{fig:ecfar-parameter-reference}]{%
		\makebox[0.37\textwidth][c]{%
			\includegraphics[height=0.235\textwidth]{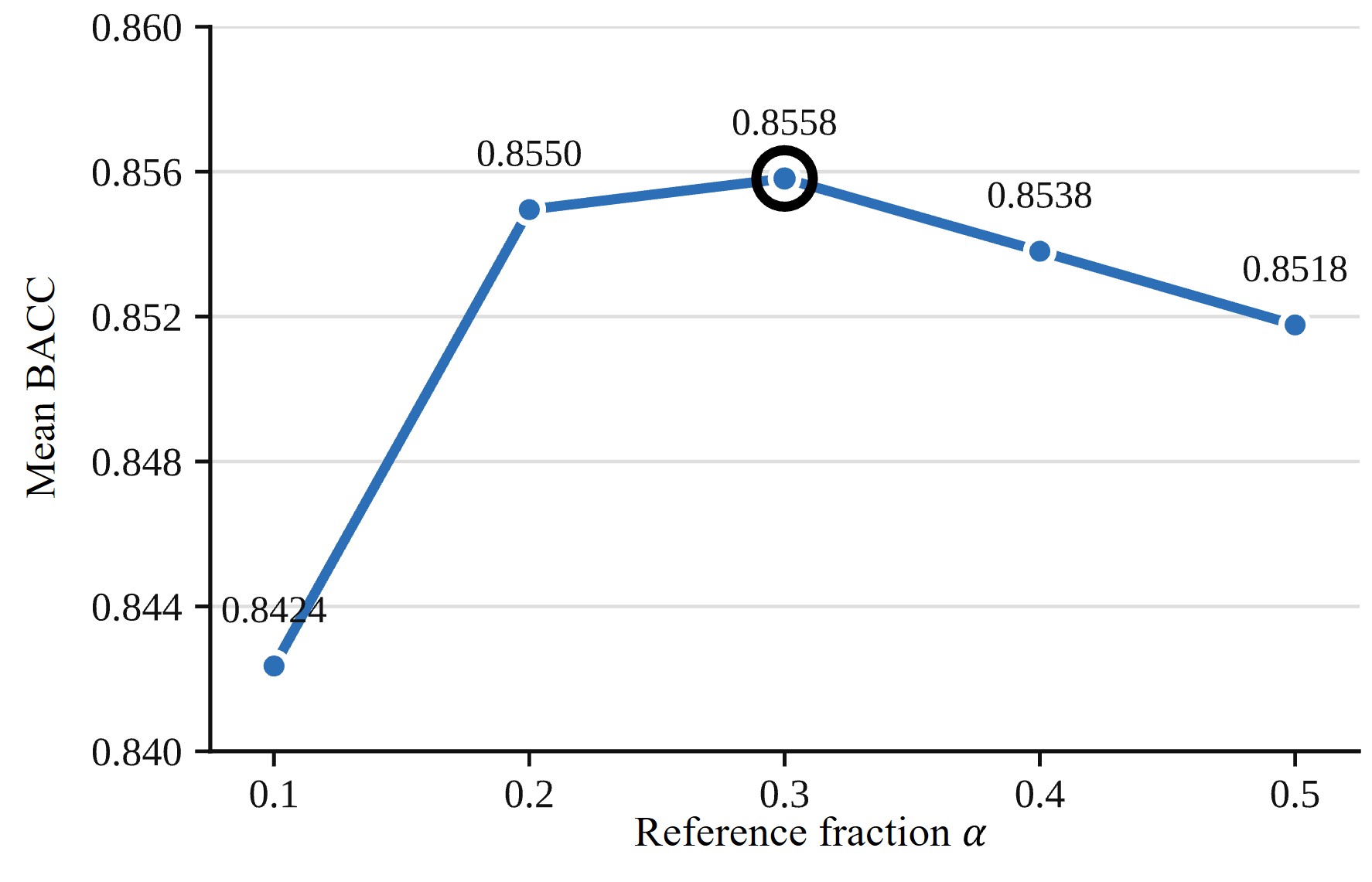}}}
	\caption{Parameter analysis of P-count and E-CFAR. (a) Mean AUC of P-count for different past and future temporal windows using a $3\times3$ spatial neighborhood; the configuration with both windows set to zero is excluded. (b) Mean BACC of E-CFAR for different temporal-block durations and spatial-grid resolutions. (c) Mean BACC of E-CFAR for different reference fractions with the temporal-block duration and grid resolution fixed. The black outlines in (a) and (b) and the black circle in (c) indicate the selected settings, including $T_p=T_f=15$ ms in (a).}
	\label{fig:ecfar-parameter-sweeps}
\end{figure*}

    \begin{table}[t]
	\centering
	\caption{AUC comparison on the \textit{driving} sequence under different added-noise levels. Methods are ordered chronologically by publication. The best result is highlighted in orange, while the second-best result is underlined.}
	\label{tab:pcount_auc}
	\small
	\setlength{\tabcolsep}{9pt}
	\renewcommand{\arraystretch}{1.12}
	\begin{tabular}{c|ccc}
		\toprule
		Method & 15\% & 30\% & 50\% \\
		\midrule
		BAF     & 0.7465 & 0.7445 & 0.7421 \\
		DWF     & 0.6233 & 0.6165 & 0.6098 \\
		STCF    & 0.8615 & 0.8583 & 0.8545 \\
		MLPF    & 0.9042 & 0.9008 & 0.8964 \\
		PFD     & 0.8607 & 0.8590 & 0.8537 \\
		EBF     & \underline{0.9278} & \underline{0.9244} & \underline{0.9212} \\
		P-count & \bestcell{0.9384} & \bestcell{0.9355} & \bestcell{0.9324} \\
		\bottomrule
	\end{tabular}
\end{table}

    \subsubsection{Robustness to Temporally Varying BA Noise}

	Considering the potential variation in BA noise, we further evaluate the robustness of different methods under dynamic noise conditions on the BA-Shift-TV dataset.

    Fig.~\ref{fig:TVBA} presents the visual comparisons among different methods. It can be observed that some methods fail to simultaneously achieve effective noise suppression and preservation of true events under dynamic noise conditions. For example, IETS and DWF not only remove a considerable number of true events during denoising, but also leave substantial background activity noise in the filtered results.
    Further comparisons between sequences (3) and (4) reveal that as the noise level gradually increases, the denoising performance of several methods degrades significantly, with increasingly more residual noise appearing in the outputs. Such degradation can be observed in BAF, MLPF, PFD, EBF, SPIF, and the fixed-threshold P-count.
    In contrast, E-CFAR maintains stable denoising performance under different noise levels. It effectively suppresses noise events while avoiding excessive removal of true events, which is consistent with the results in Table~\ref{tab:bashift_tv}, where E-CFAR achieves the best BACC on all six sequences.
    
    Furthermore, under low-noise conditions, such as sequences (1) and (2), some methods tend to adopt overly aggressive filtering strategies, resulting in excessive removal of true events. As the noise density further increases, as shown in sequences (3) and (4), these methods become unable to adapt to the increased background activity, leading to more residual noise. By contrast, E-CFAR adaptively adjusts the decision threshold according to local background noise statistics, achieving a more stable balance between noise suppression and event preservation under varying noise densities and event activity levels.
    
    Table~\ref{tab:bashift_tv} presents the quantitative comparison of different methods on the BA-Shift-TV dataset. It can be seen that E-CFAR achieves leading BACC and F1 scores on almost all test sequences, demonstrating its ability to maintain a better balance between noise suppression and true event preservation under dynamic noise variations. Compared with the fixed-threshold P-count, E-CFAR exhibits a more evident adaptive advantage. A further comparison of their NERR values under different sequences reveals that P-count suffers from strong scene dependency. Specifically, in the \textit{wait} sequences, P-count consistently achieves higher NERR values than E-CFAR, indicating that the fixed threshold tends to perform stronger noise suppression under these conditions. However, in the \textit{move} sequences, P-count obtains lower NERR values than E-CFAR, suggesting that the same fixed threshold cannot maintain effective noise suppression when the event activity level or noise statistics change. In contrast, E-CFAR dynamically adjusts the decision threshold according to the local background noise statistics, avoiding the mismatch problem caused by fixed thresholds and maintaining more consistent denoising performance across different noise densities and event activity levels.
    
    \subsubsection{Robustness to Noise-Polarity Distribution Shifts}

    To investigate how the polarity distribution of BA noise affects different denoising methods, we conduct a robustness test using controlled changes in the noise-polarity ratio on BA-Shift-PI.
    
    Fig.~\ref{fig:PIBA} presents the qualitative comparison results of different methods. It can be observed that different methods exhibit varying degrees of sensitivity to changes in the noise-polarity ratio, with MLPF, EBF, SPIF, and P-count being noticeably affected by such variations.
    Taking P-count as an example, this method only considers same-polarity events when computing local support. As the noise polarity ratio changes from 50:50 to 90:10, noise events with the dominant polarity are more likely to provide mutual support, causing more noise events to be incorrectly retained. By comparing sequences (3) and (4) of P-count, it can be clearly observed that more residual noise remains in sequence (4). EBF exhibits a similar phenomenon, since its neighborhood support also relies on polarity consistency among events. In contrast, E-CFAR maintains consistent denoising performance under different noise polarity ratios.
    
    Table~\ref{tab:bashift_pi} presents the quantitative comparison results of different methods. E-CFAR achieves the highest BACC under all six test conditions and the highest F1 under five of them. The NERR and VERR metrics further reflect the noise suppression and signal preservation capabilities of different methods. Among them, the NERR values of MLPF, EBF, SPIF, and P-count decrease noticeably as the controlled polarity ratio shifts. On the \textit{move} sequences, when the noise polarity ratio changes from 50:50 to 90:10, the NERR of EBF decreases from 0.802 to 0.679, SPIF decreases from 0.655 to 0.565, and P-count decreases from 0.797 to 0.688, indicating greater sensitivity to the imposed distribution shift. In contrast, the NERR values of E-CFAR are 0.858 and 0.859 under the two polarity settings, respectively, showing almost no degradation. These results indicate that E-CFAR maintains a more stable operating behavior under the controlled noise-polarity distribution shifts considered in this experiment.

    \subsubsection{AUC Evaluation of P-count Separability}

	We further compare P-count with selected event-denoising methods using AUC on the \textit{driving} sequence under 15\%, 30\%, and 50\% added noise. Unlike metrics evaluated at a particular operating point, AUC characterizes the ranking of signal and noise events as the decision boundary varies, and therefore provides a threshold-independent view of the separability between signal and noise events.

	As shown in Table~\ref{tab:pcount_auc}, P-count achieves the highest AUC at all three noise levels, with EBF providing the second-highest values. Under the evaluated score and threshold sweeps, these results indicate that P-count provides stronger event ranking and better separation between signal and noise events on the \textit{driving} sequence. This comparison supports the use of P-count as the event-support statistic, while the CFAR component addresses the separate problem of selecting an operating point according to the estimated BA background.

    \subsection{Ablation Studies and Parameter Discussion}

    Parameters are selected sequentially on the \textit{Slider\_depth} sequence of ECD17 with 15\%, 30\%, and 50\% added Poisson noise. We use mean AUC to select the P-count support parameters and mean BACC to select the E-CFAR background-estimation parameters and the target false-alarm probability.

    \subsubsection{P-count Neighborhood and Bidirectional Support}

	We evaluate $3\times3$, $5\times5$, and $7\times7$ spatial windows with $T_p,T_f\in \{0,5,15,30,45\}$ ms, excluding $T_p=T_f=0$. As shown in Fig.~\ref{fig:pcount-parameter-sweep}, for the $3\times3$ neighborhood, $T_p=T_f=15$ ms provides the best performance, and bidirectional support outperforms using only past or future events. We further compare different spatial neighborhood sizes. The best mean AUC values obtained with the $5\times5$ and $7\times7$ neighborhoods are 0.9132 and 0.8991, respectively, both lower than that of the $3\times3$ neighborhood. Enlarging the spatial neighborhood therefore provides no additional benefit. Accordingly, we select $r=1$ and set both $T_p$ and $T_f$ to 15 ms.

    \subsubsection{Background-Estimation Parameters}

	With P-count fixed, we vary $\Delta T_B\in \{5,10,15,30,45,60\}$ ms and $G\in \{10,20,30,40,50,60\}$ while fixing $\alpha=0.30$. As shown in Fig.~\ref{fig:ecfar-parameter-resolution}, E-CFAR maintains relatively high BACC over a broad range of moderate-to-long temporal blocks and intermediate grid resolutions. Based on this comparison, we select $\Delta T_B=45$ ms and $G=40$.
	We then vary $\alpha\in\{0.1,0.2,0.3,0.4,0.5\}$ with $\Delta T_B=45$ ms and $G=40$ fixed. Fig.~\ref{fig:ecfar-parameter-reference} shows that $\alpha=0.30$ provides the best overall performance among the tested settings.
	Finally, with all other parameters fixed, we vary the target false-alarm probability over $P_{\mathrm{FA}}\in\{0.001,0.005,0.01,0.02,0.03,0.04,0.05\}$. Among the tested values, $P_{\mathrm{FA}}=0.01$ achieves the highest mean BACC over the three noise levels. An additional sensitivity analysis of $P_{\mathrm{FA}}$ is provided in Section~S1 of the supplementary material. The final configuration is therefore $r=1$, $T_p=T_f=15$ ms, $\Delta T_B=45$ ms, $G=40$, $\alpha=0.30$, and $P_{\mathrm{FA}}=0.01$.

	\section{Conclusion}

    This work addresses the limited adaptability of fixed decision boundaries when BA-noise statistics vary with imaging conditions. We introduce P-count as a local event-support statistic and further propose E-CFAR as a background-adaptive event denoising method. P-count characterizes local event support by counting same-polarity events within short past and future spatiotemporal neighborhoods. Building on P-count, E-CFAR estimates temporally varying and polarity-dependent BA-noise states and adaptively generates integer decision thresholds for P-count according to the current background condition. Experimental results demonstrate that E-CFAR maintains stable denoising performance under different BA-noise levels, temporal variations, and polarity-distribution shifts, while achieving a favorable balance between noise suppression and valid-event preservation. Future work will investigate background-adaptive event denoising for online processing and explore the integration of explicit background statistical modeling with neural networks to further improve adaptability in more complex and dynamic scenarios.

	\bibliographystyle{IEEEtran}
	\bibliography{main}
\end{document}